\documentclass[11pt,a4paper]{article}
\usepackage[a4paper,hmargin=70.87bp,top=85bp,bottom=100bp,headheight=0pt,headsep=0pt,footskip=45bp]{geometry}
\usepackage{mathpazo}
\usepackage{microtype}
\usepackage[hyphens]{url}
\usepackage[numbers,sort&compress]{natbib}
\usepackage{graphicx,amsmath,amssymb,booktabs,multirow,array,makecell,float,enumitem,pifont,tabularx}
\usepackage[table]{xcolor}
\usepackage{caption,fancyhdr,titlesec}
\usepackage[breaklinks,colorlinks,linkcolor=linkblue,citecolor=linkblue,urlcolor=linkblue,hypertexnames=false]{hyperref}
\definecolor{linkblue}{rgb}{0,0,1}
\definecolor{lightpink}{RGB}{255,182,193}
\definecolor{tablehead}{RGB}{204,224,244}
\definecolor{tablegroup}{RGB}{224,236,249}
\definecolor{tablepick}{RGB}{232,242,252}
\newcolumntype{Y}{>{\raggedright\arraybackslash}X}
\newcolumntype{C}{>{\centering\arraybackslash}X}
\newcommand{\appendixcontents}{\renewcommand{\numberline}[1]{\makebox[69bp][l]{Appendix ##1}}}
\newcommand{\ours}{BlackHoleMerge}

\DeclareCaptionLabelSeparator{bar}{\ \textbar\ }
\titleformat{\section}{\normalfont\bfseries\fontsize{13bp}{15.6bp}\selectfont}{\thesection.}{0.55em}{}
\titlespacing*{\section}{0pt}{17bp}{10bp}
\titleformat{\subsection}{\normalfont\bfseries\itshape\fontsize{11bp}{13.5bp}\selectfont}{\thesubsection.}{0.5em}{}
\titlespacing*{\subsection}{0pt}{14bp}{6bp}
\titleformat{\subsubsection}{\normalfont\bfseries\itshape\fontsize{11bp}{13.5bp}\selectfont}{\thesubsubsection.}{0.5em}{}
\titlespacing*{\subsubsection}{0pt}{12bp}{4bp}
\setcitestyle{numbers,square,comma}
\newcolumntype{Z}[1]{>{\hsize=#1\hsize\linewidth=\hsize\centering\arraybackslash}X}
\AtBeginDocument{\let\cite\citep}\lefthyphenmin=3\righthyphenmin=3
\hypersetup{pdftitle={BlackHoleMerge: Content-Adaptive Visual Token Compression from Within Document Parsing VLMs}}
\begin{document}
\newgeometry{left=89.29bp,right=89.29bp,top=9bp,bottom=33.57bp,headheight=0pt,headsep=0pt,footskip=14bp}
\thispagestyle{empty}
\noindent\hspace*{2.7bp}\includegraphics[width=119.55bp,height=34.97bp]{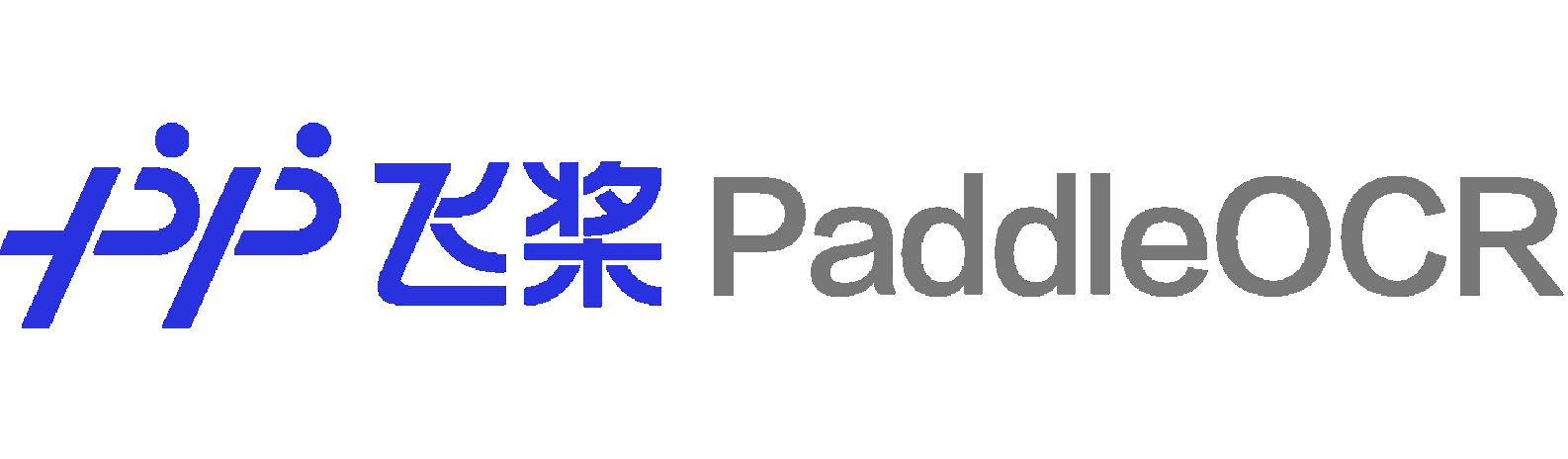}\par
\vspace{4.2bp}
{\color{black!50}\hrule height .996bp}\par
\vspace{20bp}
\begin{center}
{\fontsize{15.8bp}{19.8bp}\selectfont\bfseries BlackHoleMerge: Content-Adaptive Visual Token Compression from Within Document Parsing VLMs\par}
\vspace{11.5bp}
{\fontsize{10bp}{12.6bp}\selectfont\bfseries Mengyu Wu,
    Cheng Cui\textsuperscript{$\dagger$},
    Ting Sun,
    Suyin Liang,
    Yi Liu\par}
\vspace{2bp}
{\fontsize{8.6bp}{10.4bp}\selectfont $\dagger$Project leader\par}
\vspace{3bp}
{\fontsize{10bp}{12.6bp}\selectfont\bfseries Baidu Inc.\par}
{\fontsize{11bp}{13.5bp}\selectfont\ttfamily\bfseries paddleocr@baidu.com\par}
\vspace{23bp}
{\fontsize{14.9bp}{18bp}\selectfont\bfseries Abstract\par}
\vspace{10bp}
\end{center}
\noindent
High-resolution document parsing VLMs typically encode thousands of visual tokens per page, yet the content of a document page is highly non-uniform: text, formulas, and tables carry most of the semantic information, while blank margins and background regions occupy large portions of the page. Existing compression strategies---fixed downsampling, token pruning, and fixed-ratio merging---either overlook this density heterogeneity or discard tokens outright, making it hard to reach high compression rates without degrading fine-grained OCR performance.
We propose BlackHoleMerge, a training-based, content-adaptive method for visual-token compression in document parsing VLMs. Our approach stems from a simple observation: a pretrained document parsing VLM already embeds an annotation-free density signal within its own internal representations---the L2 norm of its ViT Key (K) vectors---which reflects the text and structural density of each page region. BlackHoleMerge translates this intrinsic signal directly into compression decisions inside the visual encoder. It preserves text- and structure-dense regions at fine granularity, while folding blank and redundant regions into these informative tokens so that information is compressed rather than discarded. We then train the model to adapt to the resulting shortened visual sequences. 
As a result, the model dynamically reallocates its visual budget according to document density, requiring neither external detectors nor predefined compression ratios. We validate BlackHoleMerge on multiple end-to-end OCR backbones: on OmniDocBench v1.6, it achieves almost 70\% average visual-token compression while maintaining nearly lossless parsing accuracy relative to the uncompressed models.
\vspace{12bp}
\begingroup\setlength{\intextsep}{0pt}
\begin{figure}[H]
\centering
\includegraphics[width=\linewidth]{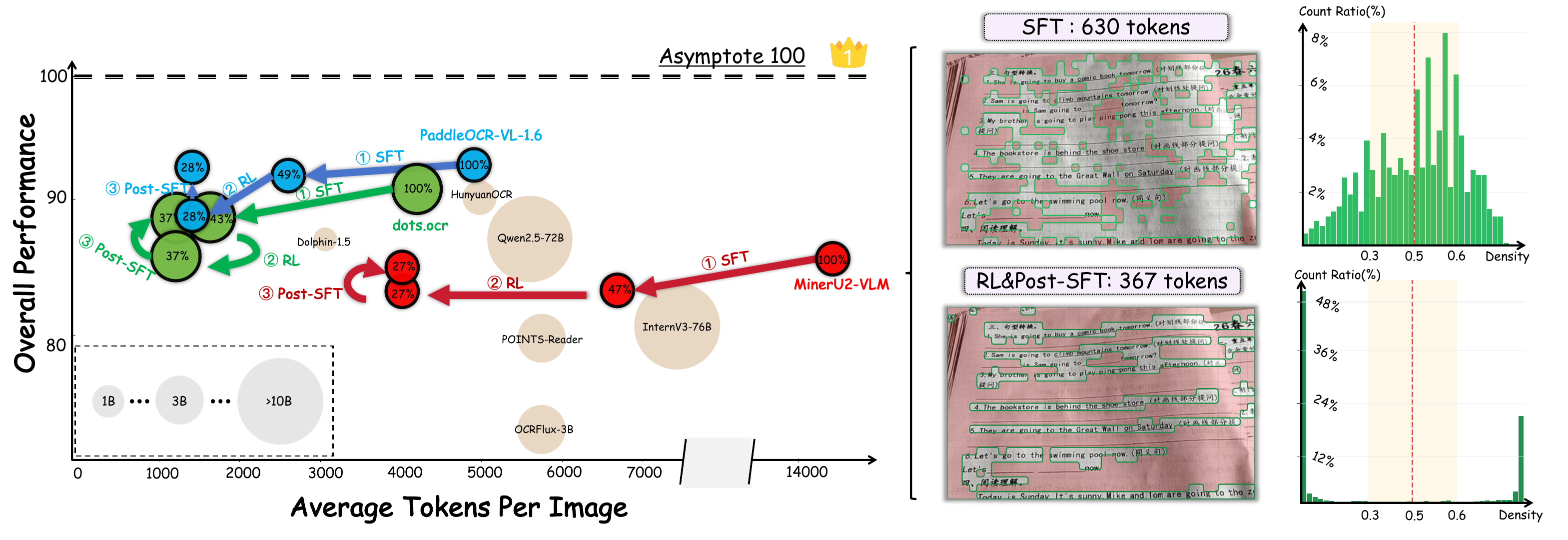}
\par
\caption{Overview of \ours{}. \emph{Left}: quality--efficiency frontier; colored paths walk each host (blue PaddleOCR-VL-1.6, green dots.ocr, red MinerU2-VLM) through SFT\,$\to$\,RL\,$\to$\,post-SFT, in-marker labels are retained tokens (\%), marker area the parameter count (inset), beige markers other parsers. \emph{Middle}\,/\,\emph{right} (PaddleOCR-VL-1.6): kept (green) vs.\ merged (pink) tokens, and per-token density after SFT and after RL$+$post-SFT; dashed line the $0.5$ surface, band the $0.3$--$0.6$ gray zone.}
\label{fig:1}

\end{figure}
\endgroup
\vfill
{\color{black!50}\hrule height .996bp}
\restoregeometry
{\setlength{\parskip}{2bp}\tableofcontents}
\clearpage
\section{Introduction}
\label{sec:intro}

Document parsing, the task of turning pages of text, formulas, tables and figures into structured output, has become infrastructure rather than a niche OCR task. What now binds foundation models is the supply of high-quality text, most of it sitting in PDFs, textbooks, reports and scanned archives; the same structured output feeds retrieval-augmented generation and knowledge bases. Parsing therefore runs over billions of pages, so cost per page, not the accuracy ceiling, decides whether a corpus can be built at all. That pressure is behind the burst of end-to-end document parsing VLMs since 2025~\cite{cui2026paddleocrvl,li2025dotsocr,mineru2vlm2025,wu2026firered}, which replace the classic detect-then-recognize stack; as they scale to higher resolution, the visual-token count dominates that cost.

Yet these parsers treat every region alike: a high-resolution page yields thousands of visual tokens, many of them blank margin, each costing the same ViT and LLM computation as one covering text, a budget mismatched with a document's non-uniform density.

Existing compression addresses only part of this: fixed projectors~\cite{li2024tokenpacker,yang2024pvc} and downsampling shorten blindly; pruning~\cite{chen2024fastv,shang2024llavaprumerge,zhang2024sparsevlm} hard-deletes the layout cues OCR needs; merging~\cite{bolya2023tome,zhang2024dockylin} keeps more but on a fixed ratio; and multi-stage cropping reintroduces the modules end-to-end VLMs removed. Hence our central question: \emph{without any external detector, can a document parsing VLM decide, from its own internal representations, which tokens to preserve and which to compress?}

Our answer is yes. The L2 norm of the ViT Key vectors is an annotation-free density signal: text and structured regions carry higher K-norms than background across five towers, most sharply in the OCR-primary ones (Table~\ref{tab:cross_model_knorm}). \ours{} acts on it inside the ViT: at an intermediate layer it keeps high-density tokens as absorbers and merges each low-density token into a nearby absorber by K-vector similarity (like a black hole absorbing matter, hence the name), avoiding both pruning's information loss and the content-independent schedule of fixed merging.

A single forward pass yields only a coarse boundary, so \ours{} adds three lightweight training stages:
\begin{itemize}[leftmargin=2.5em,itemsep=1pt,topsep=6pt,parsep=0pt]
\item \textbf{An attention-intrinsic density signal.} The ViT Key L2 norm separates content from background in five document VLMs with no per-token annotation (Fig.~\ref{fig:1}); read \emph{inside} the encoder, so later blocks shorten too.
\item \textbf{Compress-not-discard merging.} Low-density tokens are absorbed, not deleted, at a fixed decision surface; merge-aware SFT re-ranks tokens, a $\sim$74K-parameter GRPO policy~\cite{shao2024deepseekmath} sharpens the boundary under a quality--compression reward, and a short post-SFT stage re-adapts the decoder: no detector, no ratio, no keep/merge label.
\item \textbf{Generality across parser families.} One recipe turns a detect-then-crop pipeline (PaddleOCR-VL-1.6), a tiling VLM (MinerU2-VLM) and an end-to-end VLM (dots.ocr) into a single full-image pass, removing 63--73\% of visual tokens on OmniDocBench v1.6~\cite{ouyang2025omnidocbench}, matching or beating the uncompressed Overall on the first two and staying within $1.9$ points on the third, at $2.0\times$ ViT, $5.9\times$ prefill and $3.5\times$ serving on PaddleOCR-VL-1.6.
\end{itemize}

\section{Related Work}
\label{sec:related}

\subsection{Document Parsing Models}

Multi-stage pipelines~\cite{paddleocrv2,cui2026paddleocrvl,cui2025paddleocr3,wang2024mineru,niu2025mineru25} run layout analysis, cropping, and recognition; cropping suppresses background but needs several coordinated modules and is not optimized end to end. End-to-end VLMs~\cite{wei2024got,wei2025deepseekocr,deepseekocr2,feng2025dolphin,lyu2025hunyuanocr,dong2026qianfanocr,li2025dotsocr,wu2026firered} parse a whole page in one pass on a general backbone~\cite{bai2023qwenvl,wang2024qwen2vl,chen2024internvl,wu2024deepseekvl2,minicpmv2024}, but expand it into thousands of visual tokens, many covering blank margins, so visual-sequence length becomes the dominant bottleneck~\cite{shinde2025surveyefficientvlm,hu2024docowl2}. A parallel line accelerates the \emph{decoder} instead~\cite{cao2026youtuparsing,wei2026hpdparsing,xiang2026pmtp}, complementary to shortening the visual prefix.

\subsection{Visual Token Compression}

Compression methods differ in where they act, what signal drives them, and how the keep boundary is set. \textbf{Fixed} schedules (pooling, strided convolution, learnable projectors~\cite{li2024tokenpacker,fcot2025,yang2024pvc}) downsample text and margins alike, and even per-image ratio prediction~\cite{guo2025adaptivevoco} routes tokens into a fixed query set rather than allocating by density. \textbf{Pruning} drops low-value tokens by attention, norm, or learned importance~\cite{chen2024fastv,shang2024llavaprumerge,alvar2025divprune,idpruner2026,zhang2024sparsevlm,li2026occamtoken,zhu2025visionselector,hu2026illava,deng2025scope,lee2026saliencycoverage,parikh2026consensusdrop,feng2026asymvlm,lu2025rl4evit,wang2026pixelprune}, but discarded margins and layout cues cannot be recovered. \textbf{Merging} fuses tokens instead: ToMe~\cite{bolya2023tome} matches by Key \emph{similarity} under a preset ratio and DocKylin~\cite{zhang2024dockylin} slims tokens after the encoder, with related variants elsewhere in the stack~\cite{tan2025tokencarve,liu2025laco,wang2025dymu,lu2025internvlx,wang2025fourier,wang2024dynamicvlm}; both match on token features, whereas \ours{} reads the Key \emph{L2 norm} as density and uses similarity only to route absorbees. ViTCoP~\cite{luo2026vitcop} also reads the Key $L_2$ norm, but as an LLM-side saliency score for \emph{pruning}; we read it \emph{inside} the ViT for \emph{merging}, so the later encoder blocks shorten too. LayoutLite~\cite{liu2026layoutlite} likewise drops the explicit detector for token-level implicit layout analysis. \textbf{Trainable} policies~\cite{yang2025visionthink,gao2026etc,lei2026taskrelated,nacson2024docvlm,xie2026lensvlm,dora2026} learn what to keep but usually train the full model or fix a schedule.

\section{Method}
\label{sec:method}

\begin{figure}[!t]
\centering
\includegraphics[width=\linewidth]{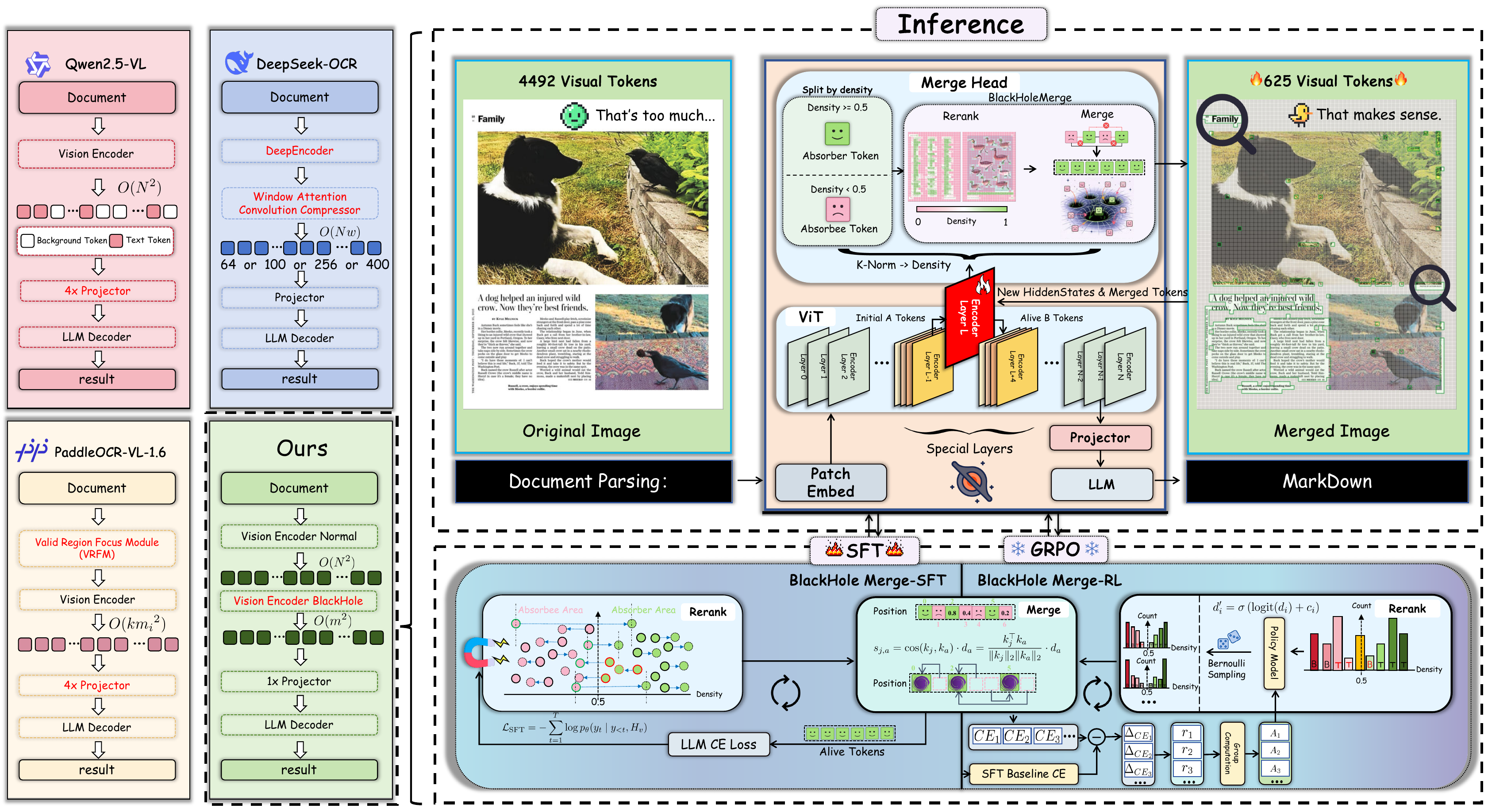}
\caption{\ours{}. \emph{Left}: where existing parsers reduce tokens versus \ours{}, inside the encoder. \emph{Top right}: inference: the merge head splits tokens by density at layer $\ell$ and routes absorbees into absorbers ($4492\!\to\!625$ here). \emph{Bottom right}: merge-aware SFT under the parsing CE loss, then GRPO scoring $G$ sampled masks against the SFT baseline CE.}
\label{fig:model_arch}
\end{figure}

Rather than compressing at the encoder end, we insert a bottleneck at an intermediate ViT layer $\ell$, fixed at inference: the Key L2 norm there estimates token density, high-density tokens serve as absorbers, and low-density ones are merged into them (Fig.~\ref{fig:model_arch}). Three stages share this bottleneck: merge-aware SFT, a lightweight RL policy, and a short post-SFT re-adaptation.

\subsection{BlackHoleMerge}

\subsubsection{K-norm Density Estimation.}

In ViT~\cite{dosovitskiy2021vit} self-attention, tokens $X\in\mathbb{R}^{N\times D}$ are projected as
\begin{equation}
Q=XW_Q, \quad K=XW_K, \quad V=XW_V,
\end{equation}
with attention weights $\mathrm{softmax}(QK^\top/\sqrt{d_h})$, $d_h$ the per-head dimension. Throughout, $k_i$ denotes the full projected Key of Eq.~(1), all heads concatenated, read after RoPE; as RoPE is a rotation it leaves $\|k_i\|_2$ intact, so the density below is position-independent while the cosine of Eq.~(3) is not. Since the Key sets how strongly a token can be matched in dot-product attention, its norm is a natural signal of content density. We verify this on 1{,}000 documents across five OCR/document VLMs~\cite{cui2026paddleocrvl,li2025dotsocr,mineru2vlm2025,wu2026firered} (Table~\ref{tab:cross_model_knorm}), labeling patches by whether their center lies in a GT content box and scoring each signal by layer-averaged AUROC and by the longest contiguous run of discriminative layers (AUROC$>0.5$), as an intermediate bottleneck needs a band, not a single-layer peak. On the OCR-primary hosts (PaddleOCR-VL-1.5/1.6, FireRed-OCR) the Key norm gives the top AUROC and by far the longest run (PaddleOCR-VL-1.6: $0.739$, $92.6\%$ of layers). On dots.ocr and MinerU2-VLM another probe scores higher; we include these two hosts \emph{because} of it, since validating only where the signal is cleanest would say nothing about generality, and keep the K-norm unchanged there.

\begin{table}[t]
    \centering
    \footnotesize
    \renewcommand{\arraystretch}{1.24}
    \setlength{\tabcolsep}{2pt}
    \begin{tabularx}{\textwidth}{l *{5}{Z{1.09}Z{.91}}}
        \toprule
        \multirow{2}{*}{\textbf{Model} (\#Layers)}
        & \multicolumn{2}{c}{\underline{\textbf{K-norm} (ours)}} & \multicolumn{2}{c}{V-norm}
        & \multicolumn{2}{c}{Q-norm} & \multicolumn{2}{c}{Post-LN}
        & \multicolumn{2}{c}{Hidden} \\
        \cmidrule(lr){2-3}\cmidrule(lr){4-5}\cmidrule(lr){6-7}\cmidrule(lr){8-9}\cmidrule(lr){10-11}
        & AUROC & D/C & AUROC & D/C & AUROC & D/C & AUROC & D/C & AUROC & D/C \\
        \midrule
        PaddleOCR-VL-1.5 (27) & \textbf{0.761} & \textbf{25/25} & 0.691 & 24/16 & 0.619 & 20/9  & 0.554 & 17/14 & 0.317 & 3/3  \\
        PaddleOCR-VL-1.6 (27) & \textbf{0.739} & \textbf{25/25} & 0.702 & 25/16 & 0.598 & 18/7  & 0.549 & 17/14 & 0.344 & 6/6  \\
        FireRed-OCR (24)      & \textbf{0.651} & \textbf{24/24} & 0.604 & 22/22 & 0.606 & 22/12 & 0.576 & 22/12 & 0.502 & 13/7  \\
        dots.ocr (42)         & 0.600 & 35/15 & 0.647 & 40/19 & 0.551 & 28/14 & 0.573 & 30/15 & \textbf{0.660} & \textbf{42/42} \\
        MinerU2-VLM (26)      & 0.572 & 7/4 & \textbf{0.683} & \textbf{24/14} & 0.534 & 10/6  & 0.503 & 9/3  & 0.268 & 5/5  \\
        \bottomrule
    \end{tabularx}
    \caption{Per-token density signals compared by text/background separability on 1{,}000 documents. \emph{D/C}: discriminative layers\,/\,longest contiguous run, out of total ViT layers (parentheses). \emph{Bold}: best per model.}
    \label{tab:cross_model_knorm}
\end{table}

The Key is not an arbitrary pick: since $q_i^\top k_j/\sqrt{d_h}=\|q_i\|\,\|k_j\|\cos\theta_{ij}/\sqrt{d_h}$, only $\|k_j\|$ is a per-token scalar that scales token $j$'s logit identically against every query: a query-independent gain on how strongly $j$ can be attended at all, which OCR training enlarges for content patches. A higher V- or Hidden-norm AUROC is therefore tower-specific, whereas this role is structural in any dot-product attention, so we read the K-norm on all hosts rather than the per-host argmax. Table~\ref{tab:cross_model_knorm} moreover probes \emph{pretrained} towers: SFT re-ranks tokens along the same K-axis (Fig.~\ref{fig:1}), so even MinerU2-VLM's narrow $7/4$ band suffices once the merge sits inside it (L20). The parsing scores are the direct test AUROC cannot give: on the two hosts where another probe wins at initialization, reading the K-norm still ends \emph{above} the uncompressed Overall on MinerU2-VLM ($84.87$ vs.\ $84.58$) and within $1.9$ points on dots.ocr, so a per-host argmax signal could at most refine these numbers, not rescue them.

For token $i$ at layer $\ell$ the raw density is $r_i=\|k_i\|_2$. To compare densities across pages we z-score the K-norms within each image and map them to $[0,1]$ via a sigmoid $\phi$:
\begin{equation}
z_i=\frac{r_i-\mu_r}{\sigma_r}, \quad d_i=\phi(z_i),
\end{equation}
where $\mu_r,\sigma_r$ are the per-image mean and std. Since $z_i=0$ is the image-level average K-norm and maps to $d_i=0.5$, we use a \emph{fixed} decision surface at $0.5$, the per-image boundary between above- and below-average density, rather than a tuned or searched threshold. Content adaptivity comes not from moving this surface but from training that relocates tokens relative to it.

\subsubsection{Absorber-based Token Merging.}

\begin{figure}[!tb]
\centering
\includegraphics[width=\linewidth]{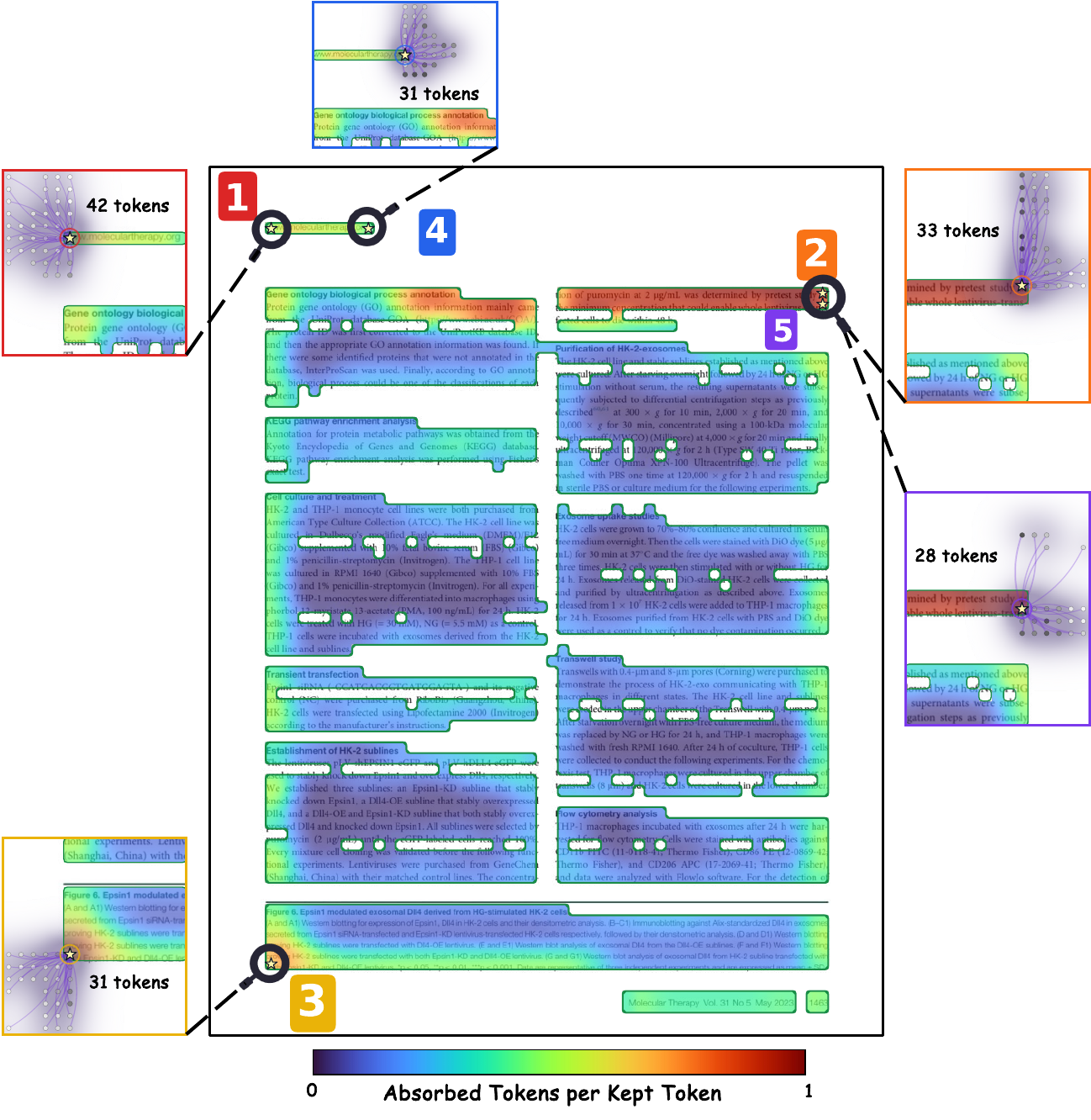}
\caption{Absorption map (PaddleOCR-VL-1.6, L9): color is each retained token's absorbee count, normalized within the page; callouts \mbox{1--5} give \emph{raw} counts.}
\label{fig:absorb_all}
\end{figure}

Tokens are split into absorbers $\mathcal{A}=\{i\mid d_i\ge0.5\}$ and absorbees $\mathcal{B}=\{i\mid d_i<0.5\}$; z-scoring puts at least one token at $z_i\ge0$, so $\mathcal{A}$ is non-empty by construction. Absorbees are merged rather than discarded, since they may still carry layout context. For $j\in\mathcal{B}$, we select the target absorber by density-weighted K-vector similarity:
\begin{equation}
a^*=\arg\max_{a\in\mathcal{A}}
\frac{k_j\cdot k_a}{\|k_j\|\|k_a\|}\cdot d_a,
\end{equation}
where the cosine term measures feature compatibility and $d_a$ modulates the score by absorber density. Since RoPE injects position into Key vectors, the similarity carries a positional component, so assignments favor nearby absorbers as a learned tendency rather than a hard constraint. Key vectors are used only for assignment; the representations merged and passed to later layers are hidden states, and absorbers keep their original grid positions, so the remaining blocks apply RoPE unchanged. For each absorber $a$ with assigned set $\mathcal{B}_a$, we aggregate density-weighted residuals:
\begin{equation}
\hat{h}_a=h_a+\sum_{j\in\mathcal{B}_a}d_j\cdot(h_j-h_a).
\label{eq:merge}
\end{equation}
Lower-density tokens thus contribute weaker residuals, and the coefficients are deliberately \emph{not} renormalized, which lets an absorber express \emph{how much} content it has swallowed: with $S_a=\sum_{j\in\mathcal{B}_a}d_j$ this is an \emph{affine} combination, convex only for $S_a\le1$. Its displacement stays small because absorbers with a large $\mathcal{B}_a$ are boundary tokens surrounded by near-uniform background (Fig.~\ref{fig:absorb_all}), so the absorbees' centroid lies close and the pre-LN blocks renormalize before the next attention; the appendix bounds the perturbation. The sequence shrinks from $N$ to $M=|\mathcal{A}|$.

\begin{figure}[!tb]
\centering
\includegraphics[width=\linewidth]{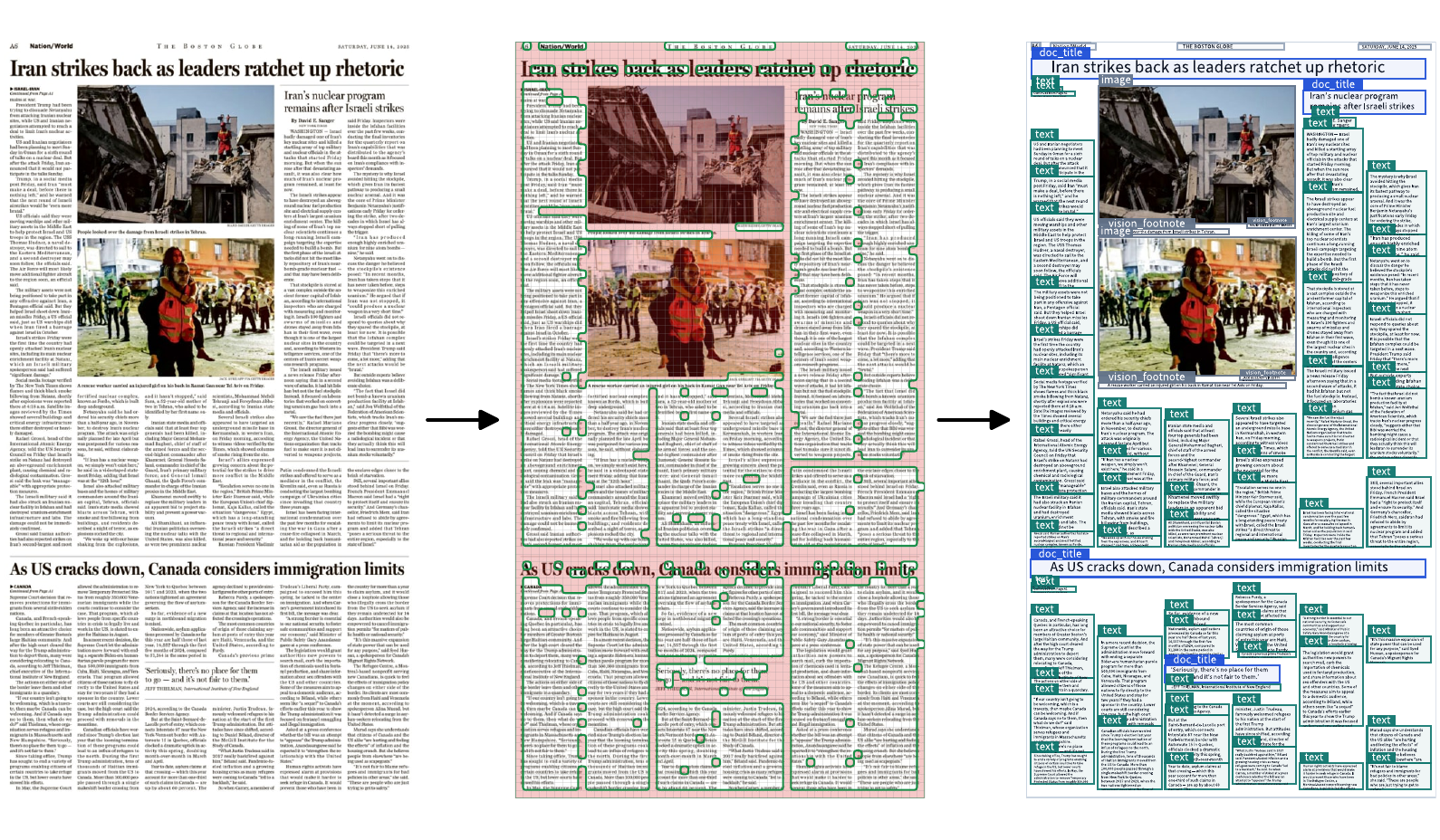}
\caption{A newspaper page (PaddleOCR-VL-1.6, L9): input, merge decisions (green retained, red absorbed, not deleted), and the parse as blue blocks.}
\label{fig:news_show}
\end{figure}

Absorption concentrates at text--background interfaces: on a newspaper page (Fig.~\ref{fig:news_show}) absorbed tokens trace inter-line and inter-column gaps while glyph regions stay absorbers.

\subsection{Training and Inference}

\subsubsection{Merge-Aware SFT.}

In the first stage \ours{} is enabled and the full model is trained end-to-end (SFT panel of Fig.~\ref{fig:model_arch}). Its role is to \emph{re-rank} tokens along the density axis, moving OCR-relevant tokens to the absorber side and blank background to the absorbee side; as density is normalized per image, this re-ranking is global.

To prevent CE from directly manipulating density weights and weakening compression, we stop the gradient of each absorbee density, keeping the aggregated form of Eq.~(\ref{eq:merge}):
\begin{equation}
\hat{h}_a=h_a+\sum_{j\in\mathcal{B}_a}\mathrm{sg}(d_j)\cdot(h_j-h_a).\label{eq:stopmerge}
\end{equation}
All absorbees are aggregated in one step from the same pre-merge hidden states, so the result is order-independent. As $\mathrm{sg}(d_j)$ controls only the forward merging strength, gradients update the ViT hidden states and Keys, reshaping the density ranking in later passes; the $0.5$ split being non-differentiable, this re-ranking is coarse: once the main text regions separate, optimization saturates, leaving many tokens in the $0.3$--$0.6$ gray zone (Fig.~\ref{fig:1}, right) and motivating RL.

\subsubsection{Lightweight RL Policy.}
In the second stage we freeze the ViT, projector and LLM, and train only a policy MLP ($\sim$74K parameters) refining the keep/merge boundary on top of the SFT density ordering. A token pushed to the merge side is not deleted but reassigned to $\mathcal{B}$ and merged as in Eq.~(\ref{eq:merge}). Given the full Key vector $k_i$, it predicts a logit-space correction:
\begin{equation}
\delta_i=\mathrm{MLP}(k_i),\qquad
d_i'=\phi\!\left(\mathrm{logit}(d_i)+\delta_i\right),
\end{equation}
Reading the full Key lets the policy exploit direction beyond the norm, separating tokens of similar norm but different semantics.

We train the policy with GRPO~\cite{shao2024deepseekmath}. Per sample we draw $G=8$ masks with $m_i\sim\mathrm{Bernoulli}(d_i')$ ($m_i{=}1$ keeps token $i$), so mask $k$ sets $\mathcal{A}_k=\{i\mid m_i{=}1\}$ and Eq.~(\ref{eq:merge}) applies with the corrected $d'$. We score each compressed sequence by teacher-forcing CE and optimize
\begin{equation}
\mathcal{L}_{\mathrm{GRPO}}
=-\frac{1}{G}\sum_{k=1}^{G}
\hat{A}_k\log \pi_\theta(m_k\mid d').
\end{equation}
Mask $k$ has compression $c_k=1-M_k/N$ and score $\Delta\mathrm{CE}_k=\mathrm{CE}_{\mathrm{base}}-\mathrm{CE}_k$, with $\mathrm{CE}_{\mathrm{base}}$ the teacher-forced CE under the SFT hard mask (not the uncompressed input). The advantage has two branches,
\begin{equation}
\hat{A}_k=
\begin{cases}
\mathrm{Norm}_{\mathcal{G}_{\mathrm{safe}}}(c_k), & \Delta\mathrm{CE}_k\ge0,\\[3pt]
\Delta\mathrm{CE}_k\,(1+\mathrm{drop\_conf}_k), & \Delta\mathrm{CE}_k<0,
\end{cases}
\end{equation}
with $\mathrm{drop\_conf}_k=\sum_{i\in\mathcal{S}_{\mathrm{drop}}}(d_i-0.5)\,/\,\sum_{i\in\mathcal{S}_{\mathrm{sft}}}(d_i-0.5)$, where $\mathcal{S}_{\mathrm{sft}}$ are tokens kept by the SFT hard mask and $\mathcal{S}_{\mathrm{drop}}$ the high-confidence ones additionally removed by the rollout. $\mathrm{Norm}_{\mathcal{G}_{\mathrm{safe}}}$ z-scores $c_k$ within the safe group $\mathcal{G}_{\mathrm{safe}}=\{k\mid\Delta\mathrm{CE}_k\ge0\}$, returning $0$ when that group holds fewer than two rollouts, so quality-preserving rollouts compete on compression alone.

GRPO thus needs no token-level keep/merge labels, only relative comparison among masks of the same input. The post-RL density is more polarized than after SFT (Fig.~\ref{fig:1}, right), and the policy MLP compresses the SFT output from 630 to 367 tokens with the backbone frozen.
Table~\ref{tab:density_keep} quantifies both steps at L9 under the same patch labeling. Only the out-of-box side is a clean label, since a box also encloses inter-line and inter-word whitespace, so the in-box mean and the Gap are understated, which is why the in-box keep ratio can fall to $56.5\%$ at no accuracy cost. On that side, merge-aware SFT moves out-of-box density from $0.441$ to $0.423$ and RL then to $0.082$, collapsing the gray zone from $61.9\%$ to $4.2\%$; without merge-aware SFT, RL reaches comparable compression but leaves out-of-box density at $0.238$ and a third of the tokens gray.

\begin{table}[t]
\centering
\footnotesize
\setlength{\tabcolsep}{3pt}
\renewcommand{\arraystretch}{1.24}
\begin{tabularx}{\columnwidth}{l *{6}{C}}
\toprule
\multirow{2}{*}{\textbf{Stage}} & \multicolumn{3}{c}{\textbf{K-norm density}} & \multicolumn{3}{c}{\textbf{Keep ratio} (\%)} \\
\cmidrule(lr){2-4}\cmidrule(lr){5-7}
& \textbf{In} & \textbf{Out}$\downarrow$ & \textbf{Gap}$\uparrow$ & \textbf{Gray}(\%)$\downarrow$ & \textbf{In} & \textbf{All} \\
\midrule
Pretrained             & 0.597 & 0.441 & 0.156 & 68.7 & 77.1 & 57.0 \\
Merge-aware SFT       & 0.617 & 0.423 & 0.194 & 61.9 & 80.6 & 55.8 \\
No-merge$+$RL          & 0.463 & 0.238 & 0.225 & 34.4 & 45.8 & 31.6 \\
\rowcolor{tablepick}
\textbf{\ours{}} & 0.565 & \textbf{0.082} & \textbf{0.483} & \textbf{4.2} & 56.5 & \textbf{28.1} \\
\bottomrule
\end{tabularx}
\caption{Density and keep ratio at the L9 bottleneck. \emph{In-/Out-box}: patch center inside\,/\,outside a GT content box; Gap $=$ In $-$ Out; \emph{Gray}: share of tokens with $0.3<d_i<0.6$; \ours{} $=$ SFT$+$RL.}
\label{tab:density_keep}
\end{table}

\subsubsection{Post-SFT Re-adaptation.}
The RL reward is only \emph{indirectly} sensitive to structural tokens: merging a table- or formula-layout token barely moves the teacher-forced CE, though its cost surfaces at the sequence level, so the frozen decoder now sees a shifted distribution (not reward gaming). A short post-SFT stage freezes the ViT and policy MLP and unfreezes only the projector and LLM; with keep/merge decisions frozen, this recovers decoding quality, notably structured content, at unchanged compression.

\subsubsection{Inference.}
Inference runs the post-SFT model with the merge \emph{behind} the policy: the $0.5$ split and Eq.~(\ref{eq:merge}) act on the corrected $d_i'$, not the raw $d_i$, and the correction is applied once, deterministically. Should it leave $\mathcal{A}$ empty, the token with the largest $d_i'$ is kept. The compressed sequence then passes through the remaining ViT blocks, projector and LLM.

\begin{figure}[!tb]
\centering
\includegraphics[width=\linewidth]{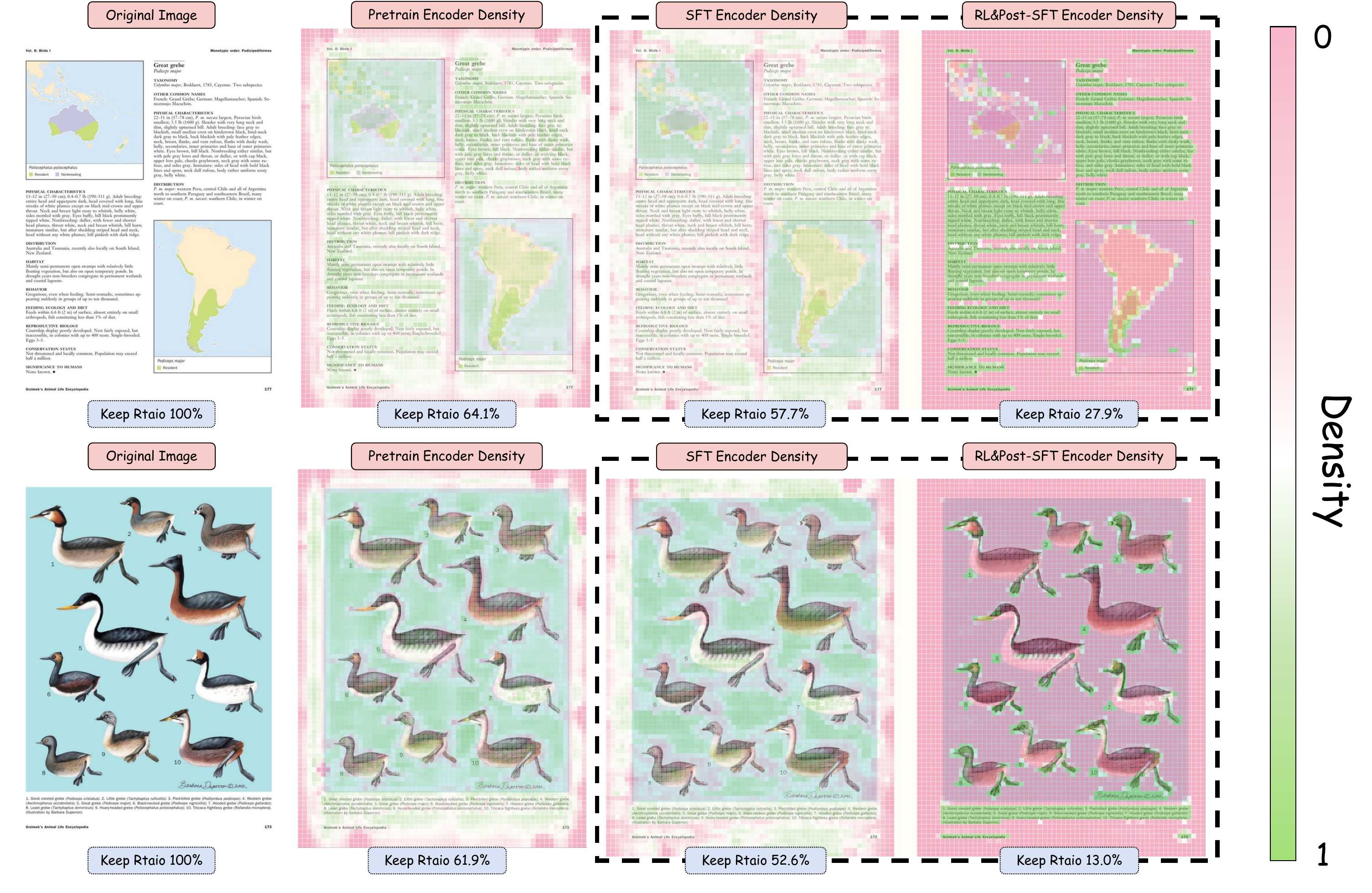}
\caption{Per-token density (pink low, green high) on a geography page (L9, top) and an illustrated plate (L6, bottom). Columns: input, pretrained tower, merge-aware SFT, RL$+$post-SFT; \emph{Keep Ratio} is the share on the absorber side.}
\label{fig:overview}
\end{figure}

Fig.~\ref{fig:overview} shows two PaddleOCR-VL-1.6 cases (L9, L6).

\section{Experiments}
\label{sec:experiments}

\subsection{Experimental Setup}

\textbf{Models and protocol.}
We evaluate \ours{} inside three parser families: PaddleOCR-VL-1.6~\cite{cui2026paddleocrvl}, MinerU2-VLM~\cite{mineru2vlm2025} and dots.ocr~\cite{li2025dotsocr}. For the first two we bypass the native crop/tiling front-end and run a single full-image pass, so the measured compression is due to the VLM alone.

\textbf{Datasets and metrics.}
Experiments are mainly on OmniDocBench v1.6~\cite{ouyang2025omnidocbench} under its official parsing metrics (TextEdit, Formula CDM, Table TEDS/TEDS$_{\mathrm{s}}$, Reading-Order Edit, Overall); efficiency is input/retained visual tokens and ViT/prefill TFLOPs. Every parsing number is a mean over at least five runs, hence the small offsets from published single-run figures, and we call a difference real only when it holds in every run. All settings train on the same ${\sim}9$M pages labelled by PaddleOCR-VL-1.6~\cite{cui2026paddleocrvl} (page-level parsing targets, never keep/merge labels), disjoint from both benchmarks, so differences come from the compression path, not the data.

\textbf{Compared methods and what is comparable.}
We use two settings. (i) Compression operators attached to the \emph{same} no-merge backbone~(2), itself given the full 9M-page SFT: \emph{non-adaptive} IDPrune-/ToMe-/DivPrune-style operators~\cite{idpruner2026,bolya2023tome,alvar2025divprune} matched to the per-image rate of~(6), plus the content-adaptive but non-OCR DocKylin-DTS. ``-style'' marks a \emph{faithful} reimplementation, with the same initialization, per-image budget and backbone and only the insertion point adapted (per operator in the appendix); post-hoc attachment is the intended use of all four, which are training-free by design, so training budget is not the free variable. Row~(3) covers the trainable case: SFT runs without the merge, after which the \ours{} operator and GRPO policy are inserted and trained exactly as in~(6), so it differs from~(6) only in lacking the merge-aware SFT prior. (ii) Officially released systems, as \emph{references only}: bypassing the native front-end makes row~(1) a different input protocol, not a target. More visual tokens carry more information, so a pipeline that crops regions and re-reads them at high resolution has a higher ceiling by construction, and the question here is how much of a fixed budget can be removed, not who scores highest. Row~(2) shares inputs, data and hardware with~(6) and is the reference for it.

\subsection{Ablation Study and Analysis}

\begin{table}[t]
\centering
\fontsize{7.35}{8.9}\selectfont
\setlength{\tabcolsep}{1.1pt}
\renewcommand{\arraystretch}{1.12}
\begin{tabular*}{\textwidth}{@{\extracolsep{\fill}}l c c c c cccccc@{}}
\toprule
\multirow{2}{*}{\textbf{Stage / method}} & \multicolumn{2}{c}{\textbf{Vision Tokens}} & \multicolumn{2}{c}{\textbf{TFLOPs/page}} & \multicolumn{6}{c}{\textbf{OmniDocBench v1.6 Results}} \\
\cmidrule(lr){2-3}\cmidrule(lr){4-5}\cmidrule(lr){6-11}
& \textbf{Input} & \textbf{Merged} & \textbf{ViT}$\downarrow$ & \textbf{Prefill}$\downarrow$ &
\textbf{Text}$^{\mathbf{Edit}}$$\downarrow$ &
\textbf{CDM}$\uparrow$ &
\textbf{TEDS}$\uparrow$ &
\textbf{TEDS}$^{\mathbf{S}}$$\uparrow$ &
\textbf{R-ord}$^{\mathbf{Edit}}$$\downarrow$ &
\textbf{Overall}$\uparrow$ \\
\midrule
\rowcolor{tablegroup}
\multicolumn{11}{c}{\textbf{PaddleOCR-VL-1.6}\,---\,merge layer 9 of 27} \\
\textit{(1) Official}$^\dagger$(pipeline)       & 4954 & 1202$_{-76\%}$ & 6.87 & 0.84 & 0.033 & 97.49 & 94.76 & 97.11 & 0.127 & 96.33 \\
\underline{(2) [NoMerge]-\{SFT\}} & 4954 & 4954$_{-0\%}$ & \underline{7.13} & \underline{6.17} & \underline{0.045} & \underline{94.00} & \underline{88.32} & \underline{91.31} & \underline{0.141} & \underline{92.61} \\
\quad $+$ DivPrune-style   (fixed) & 4954 & 1434$_{-71\%}$ & 7.13 & 1.03 & 0.990 & 0.48 & 0.00 & 0.00 & 0.768 & 0.32 \\
\quad $+$ IDPrune-style    (fixed) & 4954 & 1434$_{-71\%}$ & 7.13 & 1.03 & 0.996 & 0.00 & 0.00 & 0.00 & 0.805 & 0.13 \\
\quad $+$ ToMe-style       (fixed) & 4954 & 1434$_{-71\%}$ & 5.06 & 1.03 & 0.683 & 0.00 & 0.81 & 12.83 & 0.566 & 15.50 \\
\quad $+$ DocKylin-DTS (adaptive) & 4954 & 1661$_{-66\%}$ & 7.13 & 1.25 & 0.922 & 3.29 & 6.04 & 8.52 & 0.720 & 5.70 \\
(3) [NoMerge]-\{SFT\} $+$ [BHM]-\{RL\} & 4954 & 2029$_{-59\%}$   & 4.06 & 1.75 & 0.069 & 91.77 & 78.70 & 83.12 & 0.165 & 87.87 \\
(4) [BHM]-\{SFT\}                    & 4954 & 2428$_{-51\%}$   & 4.36 & 2.11 & 0.063 & 93.66 & 87.93 & 91.30 & 0.154 & 91.77 \\
(5) [BHM]-\{SFT$+$RL\} & 4954 & 1434$_{-71\%}$   & 3.54 & 1.05 & 0.049 & 94.65 & 78.68 & 82.77 & 0.145 & 89.48 \\
\textbf{(6) [BHM]-\{SFT$+$RL$+$Post-SFT\}} & 4954 & 1434$_{-71\%}$ & 3.54 & 1.05 & \textbf{0.049} & \textbf{95.50} & \textbf{87.62} & \textbf{91.04} & \textbf{0.138} & \textbf{92.76} \\
\midrule
\rowcolor{tablegroup}
\multicolumn{11}{c}{\textbf{MinerU2-VLM}\,---\,merge layer 20 of 26} \\
\textit{(1) Official}$^\dagger$(tiling vlm)       & 7306 & 7306$_{-0\%}$ & 8.55 & 9.82 & 0.102 & 82.42 & 81.38 & 84.88 & 0.198 & 84.54 \\
\underline{(2) [NoMerge]-\{SFT\}} & 14580   & 14580$_{-0\%}$   & \underline{35.59}  & \underline{28.72} & \underline{0.117} & \underline{83.26} & \underline{82.17} & \underline{86.66} & \underline{0.182} & \underline{84.58} \\
(3) [NoMerge]-\{SFT\} $+$ [BHM]-\{RL\} & 14580   & 7294$_{-50\%}$    & 30.81    & 9.80   & 0.112 & 80.01 & 78.44 & 81.25 & 0.190 & 82.42 \\
(4) [BHM]-\{SFT\}                    & 14580   & 6815$_{-53\%}$    & 30.58    & 8.87   & 0.104 & 83.15 & 77.90 & 81.97 & 0.189 & 83.55 \\
(5) [BHM]-\{SFT$+$RL\} & 14580   & 3937$_{-73\%}$    & 29.43    & 4.15   & 0.098 & 84.27 & 76.18 & 77.48 & 0.189 & 83.55 \\
\textbf{(6) [BHM]-\{SFT$+$RL$+$Post-SFT\}}  & 14580   & 3937$_{-73\%}$     & 29.43    & 4.15   & \textbf{0.099} & \textbf{84.27} & \textbf{80.25} & \textbf{85.28} & \textbf{0.186} & \textbf{84.87} \\
\midrule
\rowcolor{tablegroup}
\multicolumn{11}{c}{\textbf{dots.ocr}\,---\,merge layer 32 of 42} \\
\textit{(1) Official}$^\dagger$(e2e vlm)            & 21510 & 5377$_{-75\%}$ & 211.36 & 21.67 & 0.054 & 90.88 & 86.51 & 89.98 & 0.139 & 90.66 \\
\underline{(2) [NoMerge]-\{SFT\}} & 3943 & 3943$_{-0\%}$ & \underline{13.61} & \underline{12.40} & \underline{0.101}  & \underline{94.51} & \underline{87.04} & \underline{89.92} & \underline{0.190} & \underline{90.48} \\
(3) [NoMerge]-\{SFT\} $+$ [BHM]-\{RL\} & 3943 & 1637$_{-58\%}$ & 11.76 & 5.16 & 0.099     & 91.55    & 79.88    & 82.41    & 0.204    & 87.18 \\
(4) [BHM]-\{SFT\}                    & 3943 & 1702$_{-57\%}$ & 11.80 & 5.35 & 0.111 & 93.06 & 86.99 & 89.29 & 0.193 & 89.65 \\
(5) [BHM]-\{SFT$+$RL\} & 3943 & 1474$_{-63\%}$ & 11.64 & 4.68 & 0.104 & 93.48 & 76.15 & 80.01 & 0.203 & 86.41 \\
\textbf{(6) [BHM]-\{SFT$+$RL$+$Post-SFT\}} & 3943 & 1474$_{-63\%}$ & 11.64 & 4.68 & \textbf{0.099} & \textbf{92.59} & \textbf{83.04} & \textbf{88.55} & \textbf{0.193} & \textbf{88.58} \\
\bottomrule
\end{tabular*}
\caption{Per-stage progression and attached baselines on OmniDocBench v1.6. BHM $=$ \ours{}; \emph{[BHM]}\,/\,\emph{[NoMerge]} says whether the braced stages ran with the merge, (fixed)\,/\,(adaptive) the budget type. Subscripts: compression rate; \emph{bold}: row~(6). $^\dagger$ own crop protocol; DocKylin-DTS is post-encoder, so its ViT is unchanged.}
\label{tab:omnidocbench_compare}
\end{table}

Since the bottleneck sits at an \emph{intermediate} ViT layer, the saving is asymmetric: at~(6) the ViT/prefill gains are $2.0\times$/$5.9\times$ on PaddleOCR-VL-1.6 (L9), $1.2\times$/$6.9\times$ on MinerU2-VLM (L20, whose $14580$-token input makes prefill dominant) and $1.2\times$/$2.7\times$ on dots.ocr (L32). Fig.~\ref{fig:1} (left) is the quality--compression frontier this table traces: each host ends near its uncompressed Overall with $63$--$73\%$ fewer tokens: two match or exceed the baseline, while dots.ocr remains within $1.9$ points. It carries no rate to sweep, since the $0.5$ surface is fixed and the retained count is whatever the trained density distribution leaves above it, so the frontier is walked by training stages, not by a ratio knob. Rows~(1)--(6) trace the compression path from the uncompressed target~(2); three findings hold across all hosts.
\begin{itemize}[leftmargin=2.5em,itemsep=1pt,topsep=6pt,parsep=0pt]
\item \textbf{Overall-preserving or better.} \ours{}~(6) \emph{exceeds} the uncompressed baseline~(2) on PaddleOCR-VL-1.6 and MinerU2-VLM at $71\%$/$73\%$ reduction, and costs $1.9$ Overall points on dots.ocr. That gap is structural, not textual: TextEdit even improves ($0.101\!\to\!0.099$) and reading order is unchanged, while Table TEDS carries $-4.0$ of it, the line between uniform cell background and a thin rule being the hardest to draw.
\item \textbf{The RL dip is consistent with a decoder distribution shift.} With the backbone frozen, RL raises compression from $51$--$57\%$ to $63$--$73\%$ $(4)\!\to\!(5)$, but as its teacher-forced CE reward hardly moves when a table rule or formula-layout token is merged,~(5) sharpens text while losing structure (PaddleOCR-VL-1.6 TextEdit $0.063\!\to\!0.049$ vs.\ Table TEDS $87.93\!\to\!78.68$); a brief decoder-only post-SFT~(6) recovers it at no extra tokens (MinerU2-VLM TEDS-S $81.97\!\to\!77.48\!\to\!85.28$).
\item \textbf{What collapses is the operator, not the training protocol.} At the same or a looser budget every attached operator collapses (Overall $<\!16$ on PaddleOCR-VL-1.6, and $5.70$ for DocKylin-DTS, which keeps $227$ more tokens than~(6)). Two controls rule out under-adaptation: the operators read a backbone that received the same 9M-page SFT as~(6), and row~(3), which shares backbone, corpus and RL budget and lacks only the merge-aware SFT prior, lands $1.4$--$4.9$ points behind \ours{} instead of near zero. What fails is the criterion: these operators were designed for natural-image VQA, where losing a patch costs a detail, not a glyph.
\end{itemize}

Table~\ref{tab:omni_compression} breaks the rate down by category on Omni\-Doc\-Bench v1.6 and PureDocBench~\cite{li2026puredocbench} against BBox$^{\mathrm{GT}}$, the bound an \emph{oracle} layout detector reaches by dropping every token outside a GT box. We exceed it on 18 of 19 categories, the sole exception being Magazine, whose dense mixed text/graphics leaves less safely removable. The signal therefore does not merely rediscover layout boxes: it also merges whitespace and uniform cell background \emph{inside} regions a box criterion must keep.

\begin{table}[t]
\centering
\footnotesize
\setlength{\tabcolsep}{2pt}
\renewcommand{\arraystretch}{1.18}
\begin{tabular*}{\columnwidth}{@{\extracolsep{\fill}}lccc c lccc@{}}
\toprule
\multicolumn{4}{c}{\textit{OmniDocBench v1.6}} & & \multicolumn{4}{c}{\textit{PureDocBench}} \\
\cmidrule(r){1-4}\cmidrule(l){6-9}
\textbf{Category} & \textbf{GT} & \textbf{Ours} & \textbf{Gain} & &
\textbf{Category} & \textbf{GT} & \textbf{Ours} & \textbf{Gain} \\
\midrule
PPT       & 61.85 & 79.82 & +17.97 & & Technical   & 52.80 & 77.45 & +24.65 \\
Book      & 64.37 & 75.20 & +10.83 & & Finance     & 58.87 & 76.20 & +17.33 \\
Paper     & 54.22 & 64.49 & +10.27 & & Medical     & 56.10 & 75.71 & +19.61 \\
Exam      & 60.80 & 65.32 & +4.52  & & Publishing & 51.55 & 72.88 & +21.33 \\
Textbook  & 70.04 & 75.57 & +5.53  & & Academic    & 52.67 & 71.52 & +18.85 \\
Newspaper & 40.65 & 41.17 & +0.52  & & Certificate & 68.95 & 70.70 & +1.75  \\
Magazine  & 73.13 & 56.81 & $-$16.32 & & Logistics & 69.14 & 70.32 & +1.18  \\
Report    & 56.80 & 74.89 & +18.09 & & Legal       & 45.01 & 70.30 & +25.29 \\
Note      & 51.33 & 74.12 & +22.79 & & Education   & 43.41 & 68.60 & +25.19 \\
          &       &       &        & & Business    & 42.72 & 68.44 & +25.72 \\
\bottomrule
\end{tabular*}
\caption{Category-level compression rate (\%), mean over three hosts. \emph{GT}: BBox$^{\mathrm{GT}}$ oracle bound; Gain $=$ Ours $-$ GT.}
\label{tab:omni_compression}
\end{table}

\begin{figure}[t]
\centering
\includegraphics[width=0.8\linewidth]{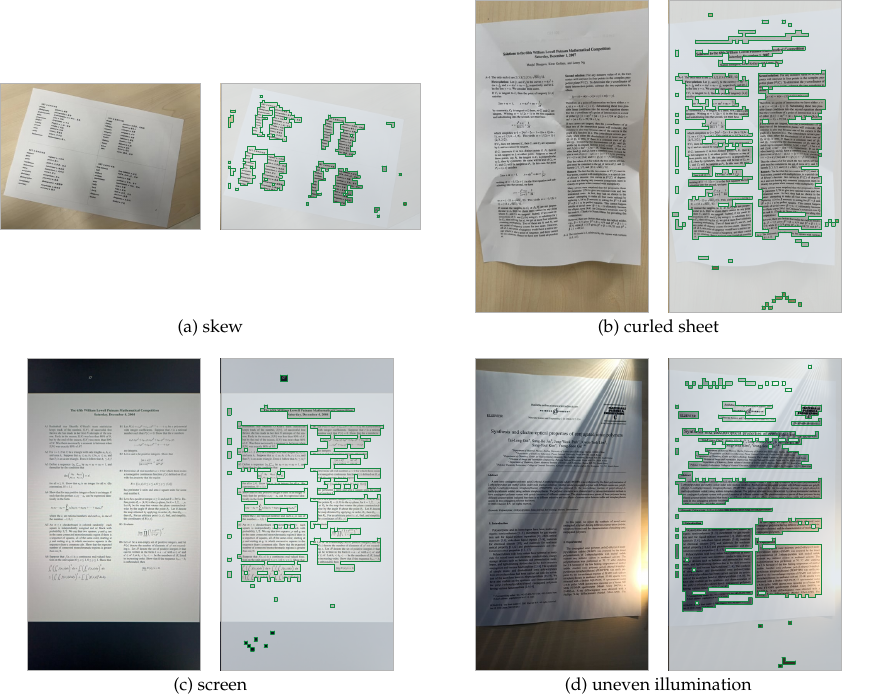}
\caption{Four photographed pages from Real5-OmniDocBench, one per acquisition condition. In each pair, the photograph is on the left and the retained-token map of the same L9 checkpoint on the right; green contours enclose retained patches and gray shading marks patches merged into a retained token.}
\label{fig:hard_cases}
\end{figure}

\paragraph{Photographed pages.}
The pages above are flat digital renderings, so the page fills the image. A page photographed by hand is different: the sheet covers part of the frame, and the rest is desk, screen bezel or shadow. Figure~\ref{fig:hard_cases} shows four pages of Real5-OmniDocBench~\cite{zhou2026real5omnidocbench}, one per acquisition condition, each next to the tokens that the same L9 checkpoint retains. The retained patches follow the text through the rotation, the curl, the screen and the uneven light, while most of the desk around the sheet and of the screen bezel is merged into a neighbouring token. Nothing tells the criterion where the page ends; it reads the density from the Key vectors of the photograph as it comes, and a few isolated patches on the desk, the bezel or the blank paper stay above the surface. Appendix~\ref{sec:supp_vis} shows 51 pages with their dataset annotations.

\subsection{Efficiency Improvement}

\begin{table}[t]
\centering
\footnotesize
\setlength{\tabcolsep}{2pt}
\renewcommand{\arraystretch}{1.18}
\begin{tabular*}{\columnwidth}{@{\extracolsep{\fill}}lccc c lccc@{}}
\toprule
\textbf{Metric} & \textbf{Layer 3} & \textbf{Layer 6} & \textbf{Layer 9} & &
\textbf{Metric} & \textbf{Layer 3} & \textbf{Layer 6} & \textbf{Layer 9} \\
\midrule
Merged                                 & 1511  & 1421  & \textbf{1434}  & & CDM$\uparrow$                           & 95.08 & 93.77 & \textbf{95.50} \\
Rate (\%)                              & 69.5  & 71.3  & \textbf{71.1}  & & TEDS$\uparrow$                          & 87.20 & 85.93 & \textbf{87.62} \\
ViT$\downarrow$                        & 2.45  & 2.95  & \textbf{3.54}  & & TEDS$^{\mathrm{S}}$$\uparrow$       & 90.41 & 89.33 & \textbf{91.04} \\
Prefill$\downarrow$                    & 1.46  & 1.10  & \textbf{1.05}  & & R-ord$^{\mathrm{Edit}}$$\downarrow$ & 0.146 & 0.139 & \textbf{0.138} \\
Text$^{\mathrm{Edit}}$$\downarrow$ & 0.056 & 0.045 & \textbf{0.049} & & Overall$\uparrow$                       & 92.23 & 91.75 & \textbf{92.76} \\
\bottomrule
\end{tabular*}
\caption{Merge-layer sweep of the full \ours{} recipe on PaddleOCR-VL-1.6; 4954 input tokens, TFLOPs/page, \emph{bold}: Layer 9.}
\label{tab:layer_sweep}
\end{table}

\textbf{Where the saving comes from.}
With the merge at layer $\ell$ of $L$, let $\lambda=\ell/L$ and $\gamma=M/N$: only the last $L-\ell$ blocks shorten, so $C^{\mathrm{attn}}_{\mathrm{full}}/C^{\mathrm{attn}}_{\mathrm{merge}}=1/[\lambda+(1-\lambda)\gamma^{2}]$, meaning a late merge saves nothing while an early one with small $\gamma$ approaches the ideal $1/\gamma^{2}$. Sweeping $\ell$ (Table~\ref{tab:layer_sweep}) bears this out: the three layers land within one Overall point of each other and $\gamma$ is already stable at L3, so $\ell$ needs no search and any layer inside the contiguous discriminative band of Table~\ref{tab:cross_model_knorm} will do. We keep L9, where quality peaks, picked on the benchmark itself though the one-point spread makes it immaterial. The operator itself is negligible: one $|\mathcal{B}|\!\times\!|\mathcal{A}|$ cosine matrix, $0.3\%$ of the ViT cost at L9.

\textbf{Wall-clock training and serving.} On a $64$-page OmniDocBench v1.6 subset we compare both ends against a no-merge control differing \emph{only} in compression. Training throughput rises $1.39\times$ on the same hardware ($46.7$ vs.\ $33.7$ page/s). At serving (greedy decode) the shorter prompt ($5004\!\to\!1511$ tokens/page) gives a prefill-bound $1.68\times$/$1.71\times$ speedup at concurrency $1$/$4$, so the gain tracks prompt length, not batching. Against the released PaddleOCR-VL-1.6 pipeline (${\sim}17$ VLM requests/page), single-pass \ours{} reaches $3.93$ vs.\ $1.11$ page/s, $3.5\times$ end-to-end at serving Overall $92.49$.

  \section{Conclusion}
  \label{sec:conclusion}

  We present \ours{}, which reads the L2 norm of ViT Key vectors as an annotation-free density signal: high-density tokens stay as absorbers and low-density ones are merged into them at a per-image decision surface that training moves tokens across rather than a searched ratio. Placing the bottleneck \emph{inside} the encoder shortens the later ViT blocks too, and absorbing rather than deleting keeps the layout context pruning discards. With merge-aware SFT, a $\sim$74K-parameter GRPO policy and a short post-SFT stage, it removes 63--73\% of the visual tokens of three parser families at no cost in Overall on two of them and $1.9$ points on the third.

  The mechanism is not specific to document parsing. Every vision transformer in a dot-product attention model produces the Key vectors our density reads, and the density itself refers only to the tokens of an image, not to text or layout. We think it is worth testing on general-purpose VLMs, where an input may also contain large regions that matter little for the task---screenshots, slides, forms, or a photograph with a wide uniform background---and where the same mechanism could shorten the visual sequence without an external detector or a fixed ratio. How far this goes is open. Table~\ref{tab:cross_model_knorm} already shows that the sharpness of the K-norm signal differs across parser backbones, and on an open-ended image the boundary between an informative and an uninformative patch is less clear than on a page. We have not tested that setting; it is the direction we consider most worth pursuing.

\bibliographystyle{aaai2027}
{\small\bibliography{references}}
\clearpage
\addtocontents{toc}{\protect\appendixcontents}
\appendix
\renewcommand{\theHsection}{supp.\Alph{section}}
\setcounter{table}{0}
\setcounter{figure}{0}
\setcounter{equation}{0}
\renewcommand{\thesection}{\Alph{section}}
\renewcommand{\thesubsection}{\thesection.\alph{subsection}}
\setcounter{secnumdepth}{2}
\renewcommand{\thetable}{S\arabic{table}}
\renewcommand{\thefigure}{S\arabic{figure}}
\renewcommand{\theequation}{S\arabic{equation}}
\titleformat{\section}{\normalfont\bfseries\fontsize{13bp}{15.6bp}\selectfont}{Appendix \thesection}{0.75em}{}
\titlespacing*{\section}{0pt}{17bp}{10bp}

\section{Implementation Summary}
\label{sec:supp_impl}

Because \ours{} acts on the visual-token stream inside the encoder, a host needs only a projector that accepts a
variable-length sequence: a fixed spatial reduction assumes a rectangular token grid that an adaptive merge
destroys. Table~\ref{tab:supp_hosts} lists, for each host, where the merge sits, how the Key is read, what replaces
a fixed spatial projector, and how retained tokens reach the decoder. In every case the no-merge control uses the
same projector, so no reported gap can be attributed to the swap. The merge layer is L9 of 27 for PaddleOCR-VL-1.6,
L20 of 26 for MinerU2-VLM and L32 of 42 for dots.ocr.

\begin{table}[H]
\centering
\footnotesize
\setlength{\tabcolsep}{3pt}
\renewcommand{\arraystretch}{1.22}
\begin{tabularx}{\linewidth}{>{\raggedright\arraybackslash}p{.19\linewidth}>{\raggedright\arraybackslash}p{.28\linewidth}>{\raggedright\arraybackslash}p{.21\linewidth}Y}
\toprule
\rowcolor{tablehead}
\textbf{Host} & \textbf{Key and position} & \textbf{Projector} & \textbf{Decoder hand-off} \\
\midrule
\textbf{PaddleOCR-VL-1.6} (27-layer SigLIP, hidden 1152, 2D RoPE; merge after L9) &
Key cached in the layer forward after RoPE, not detached. Absorbers keep grid $(h_i,w_i)$; RoPE table re-indexed for L10--26; \texttt{cu\_seqlens} recomputed. &
Native $2\times2$ merger replaced by per-token LN 1152, Linear 1152$\to$4608, GELU, Linear 4608$\to$1024. &
Placeholders at the pre-merge count $N$; mRoPE on the original geometry, truncated to the retained count; unused slots trimmed. ERNIE-4.5 decoder (18 layers, 1024, GQA 16/2). \\
\textbf{MinerU2-VLM} (26-block SigLIP, hidden 1152, additive position; features from block 24; merge at L20) &
Key from the block's own \texttt{norm1} and \texttt{k\_proj} on its input, before the block runs; merge applied to the block output. No RoPE, so the Key cosine has no positional term. Position is baked in before the merge and needs no rebuild. &
Unchanged per-token \texttt{mlp2x\_gelu}: Linear 1152$\to$896, GELU, Linear 896$\to$896. &
Placeholders at the pre-merge count; retained tokens written to the leading slots; keep mask applied to embeddings, labels, position ids and sample boundaries. Qwen2-0.5B decoder; no-resize mode ($\sim$14{,}580 patches). \\
\textbf{dots.ocr} (42 blocks, hidden 1536, 2D RoPE; merge after block 32) &
Key recomputed outside the block from its \texttt{norm1} and \texttt{qkv} on the block input, with the same rotary table; merge applied to block output. Retained index mapped back to $(h_i,w_i)$; RoPE table re-indexed for blocks 33--41; \texttt{cu\_seqlens} recomputed; merge executed per image. &
\texttt{PatchMerger} bypassed; per-token Linear 1536$\to$1536 without bias, identity-initialized. &
Sequence rebuilt segment by segment with only retained tokens; attention mask and labels rebuilt; decoder positions renumbered contiguously. Decoder 28 layers, hidden 1536, GQA 12/2; evaluation cap $28\times28\times1600$ pixels. \\
\bottomrule
\end{tabularx}
\caption{What each host required. In every row the no-merge control shares the projector and positional treatment.}
\label{tab:supp_hosts}
\end{table}

One deviation in the trained checkpoints should be stated. GRPO, inference and evaluation are strictly per image,
but during the two teacher-forcing stages the mean and standard deviation of the density were pooled over the
packed micro-batch rather than computed inside each page's slice. Because the criterion compares a
token with the image mean, pooling shifts a page's surface only by the difference between its own mean K-norm and
the packed mean; measured directly, the retained sets agree with a mean IoU of $0.70$ on four pages of similar
density and $0.63$ on four mixed pages (patch ink $0.025$--$0.118$), with total retained tokens moving by $-0.6\%$
and $+15.5\%$. The released implementation z-scores each page slice; every reported number evaluates the released
checkpoints at one page per forward pass, where the two forms coincide, and the checkpoints were not retrained.

\clearpage
The four attached operators of Table~\ref{tab:omnidocbench_compare} are faithful reimplementations of the published
selection rules inside the same host (Table~\ref{tab:supp_operators}). Each keeps its authors' criterion; only the
insertion point and the plumbing around it are adapted. The two pruning operators receive the same inputs as
\ours{} (K-norm for importance, K matrix for similarity), so they are not handicapped by a weaker signal; ToMe uses
only its own cosine similarity. All are attached to the same no-merge checkpoint.

\begin{table}[H]
\centering
\footnotesize
\setlength{\tabcolsep}{2.5pt}
\renewcommand{\arraystretch}{1.22}
\begin{tabularx}{\linewidth}{>{\raggedright\arraybackslash}p{.16\linewidth}>{\raggedright\arraybackslash}p{.29\linewidth}>{\raggedright\arraybackslash}p{.29\linewidth}Y}
\toprule
\rowcolor{tablehead}
\textbf{Operator} & \textbf{Selection rule} & \textbf{Where it acts} & \textbf{Budget} \\
\midrule
IDPrune-style & Greedy ID-Selection: commit $\arg\max_j s_j$, attenuate $s\leftarrow s-\max(\mathrm{cos},0)s_i$, set $s_i=-\infty$. Importance $=$ K-norm, similarity $=$ K. &
Prunes on the pre-projector grid after all 27 encoder layers at full length; retained indices returned in raster order. &
Per-image keep ratio read from the \ours{} record. \\
DivPrune-style & Max--min diversity: $1-\cos$ distances, first token by its second-nearest distance, then minimum distance to the selected set. &
Prunes in decoder embedding space before the first decoder layer; encoder and native $2\times2$ projector run at full length. Tie-break adds $0.05$ normalized importance. &
Per-image keep ratio read from the \ours{} record. \\
ToMe-style & Bipartite soft matching on Keys; the $r$ best-matching sources per block are merged into destination tokens by size-weighted average. &
Merges inside blocks 9--26 (18 blocks), the same start layer as \ours{}; per-token projector; size vector weights later merges. &
Fixed $r$ per layer, so the budget is uniform across pages and matches \ours{} only on average. \\
DocKylin-DTS & APS gradient-threshold pixel slimming (threshold 12.0, dilation 1, floor 0.15) $+$ DTS: seeded two-cluster cosine k-means, vote over 50 informative tokens, softmax-weighted merge. &
Runs post-encoder and post-projector; parameter-free; trainable in place with the same post-SFT protocol as row~(6). &
Sets its own budget; retains 227 more tokens per page than \ours{}, so it is not disadvantaged. \\
\bottomrule
\end{tabularx}
\caption{Compression operators attached to the same no-merge checkpoint; ``-style'' marks a faithful reimplementation.}
\label{tab:supp_operators}
\end{table}

\section{Remarks on the Construction}
\label{sec:remarks}

\textbf{Density threshold and invariance.}
Write $r_i=\lVert k_i\rVert_2$ for the Key norm of token $i$, and let $\mu$ and $\sigma$ be the per-image mean and
sample standard deviation of $\{r_i\}_{i=1}^N$. With $z_i=(r_i-\mu)/(\sigma+\epsilon)$ and
$d_i=\operatorname{sigmoid}(z_i)$,
\begin{equation}
d_i\ge\tfrac12 \iff z_i\ge 0 \iff r_i\ge\mu .
\label{eq:rem_threshold}
\end{equation}
The $0.5$ surface is therefore the image-average K-norm and not a tuned number; replacing $N-1$ by $N$ in $\sigma$
only rescales the density magnitudes by $O(1/N)$. Since $\sum_i z_i=0$, a token above the surface implies another
below it. Any common positive affine map $r_i\mapsto ar_i+b$ ($a>0$) leaves every $z_i$ and the partition
unchanged, so the partition can change only through \emph{non-uniform} changes of the K-norms.

\medskip\noindent\textbf{Assignment and residual merge.}
An absorber is always present because $\max_i r_i\ge\mu$. Each absorbee chooses
$a(j)=\arg\max_{a\in\mathcal{A}}\cos(k_j,k_a)d_a$. The sum objective over $j\in\mathcal{B}$ is separable, so
independent per-token maximization is its global optimum and the assignments partition $\mathcal{B}$ into disjoint
groups. With $\hat h_a=h_a+\sum_{j\in\mathcal{B}_a}d_j(h_j-h_a)$,
\begin{equation}
\lVert\hat h_a-h_a\rVert_2\le\sum_{j\in\mathcal{B}_a}d_j\lVert h_j-h_a\rVert_2 .
\label{eq:rem_bound}
\end{equation}
The residual is not renormalized and does not conserve $\sum_i h_i$; the bound is per absorber, not uniform over a
page. In the trained model the weights on absorbed tokens are small (out-of-box density $0.082$ at L9,
Table~\ref{tab:density_keep}), which is what keeps large clusters from moving far.

\medskip\noindent\textbf{Hard decisions and the three stages.}
The keep/merge mask and the $\arg\max$ assignment are locally constant, and the density factors in the merge carry
a stop-gradient. Hence, although the forward merge is linear in $d_j$, no gradient reaches $d_j$ through the
operator:
\begin{equation}
\hat h_a=h_a+\sum_{j\in\mathcal{B}_a}\mathrm{sg}(d_j)(h_j-h_a),
\qquad
\frac{\partial\hat h_a}{\partial d_j}\bigg|_{\mathrm{sg}}=0 .
\label{eq:rem_sg}
\end{equation}
The only continuous path from the parsing loss to the densities is the native attention path: the loss updates the
Key projection through the attention logits, which changes $r_j$ and $z_j$, and a mask switches only when an update
moves a token across $r_j=\mu$. Stage~1 (merge-aware SFT) uses this path to re-rank tokens. Stage~2 (GRPO)
freezes the ViT, projector and decoder and trains only the $73{,}857$-parameter policy MLP, which corrects each
token's density logit from its Key vector; sampled masks are scored by teacher-forced CE, so the discrete
decisions are optimized without differentiating them. Stage~3 (post-SFT) freezes the ViT and the policy and
unfreezes the projector and decoder to adapt to the shorter post-RL sequence.

\medskip\noindent\textbf{Complexity.}
For an $L$-layer encoder of width $d$ on $N$ tokens, a merge after layer $\ell$ reduces the sequence to
$M=\gamma N$, with $\lambda=\ell/L$. Attention and FFN costs are
\begin{equation}
\begin{aligned}
C_{\mathrm{full}} &= LN^2d+LNd^2,\\
C_{\mathrm{merge}} &= [\ell N^2+(L-\ell)M^2]d+[\ell N+(L-\ell)M]d^2,
\end{aligned}
\label{eq:rem_cost}
\end{equation}
so the attention ratio is
\begin{equation}
\frac{C^{\mathrm{attn}}_{\mathrm{full}}}{C^{\mathrm{attn}}_{\mathrm{merge}}}
=\frac{1}{\lambda+(1-\lambda)\gamma^2}.
\label{eq:rem_ratio}
\end{equation}
A late merge saves little; with $\gamma\approx0.3$ the later blocks' attention term scales by $\gamma^2\approx0.09$.
The one-off merge costs $O(Nd)$ for the norms and z-scores and $O(|\mathcal{R}||\mathcal{A}|d)\le O(N^2d)$ for the
assignment, bounded by one attention layer and paid once. Wall-clock gains are reported in the main text
($2.0\times$ ViT and $5.9\times$ prefill at L9 on PaddleOCR-VL-1.6).

\section{Token Retention on 51 Document Pages}
\label{sec:supp_vis}

We group 51 examples by document type, interleaving flat pages from the audit set with Real5-OmniDocBench
pages photographed under skew, warping, from a screen and under uneven illumination. Every retained-token map here
comes from the same L9 checkpoint, one page per forward pass. Green contours enclose retained patches (density
$d_i'\ge0.5$); gray shading marks patches merged into a retained token rather than deleted. The reference panel
shows dataset labels, not model predictions: boxes or polygons on a muted copy of the flat page, which for a
photograph is the page it was taken of, as the photograph carries no geometric annotation. The retained share is
retained tokens divided by input tokens; the token grid tiles the whole image, so this is also the share of the
image inside the green contours. The reference share is the union of annotated regions
divided by the area of the page they belong to (the flat page for photographs), estimated on a
$1000\times1000$ grid; overlaps count once. Formula references show typeset labels, which have no spatial
regions, so no area percentage is reported. These masks illustrate the operator on individual pages, not the
aggregate results of Table~\ref{tab:omnidocbench_compare}.
\captionsetup[figure]{justification=raggedright,singlelinecheck=false,font=footnotesize,skip=3pt}
\setlength{\parindent}{0pt}
\clearpage
\vspace*{8bp}
\begin{minipage}[t]{\dimexpr0.487\linewidth\relax}\vspace{0pt}
{\fontsize{10bp}{12bp}\selectfont\bfseries Classical Chinese books}\par\vspace{2bp}
\noindent\includegraphics[width=\linewidth]{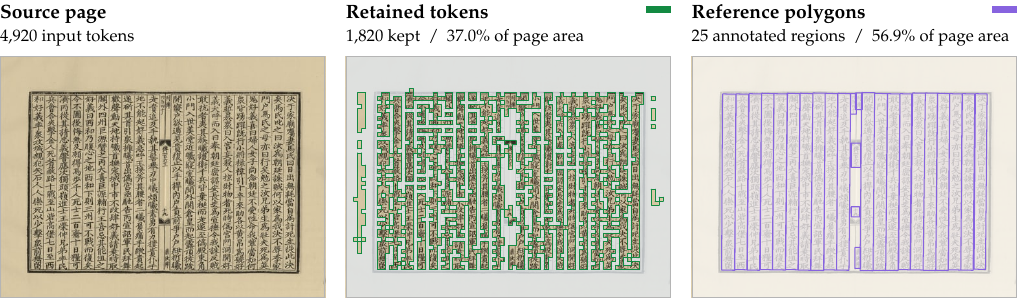}\par\vspace{1.5bp}
\captionof{figure}{A woodblock-printed classical Chinese book page.}\label{fig:case_ancient1}\par\vskip 5bp
{\fontsize{10bp}{12bp}\selectfont\bfseries Magazines}\par\vspace{2bp}
\noindent\includegraphics[width=\linewidth]{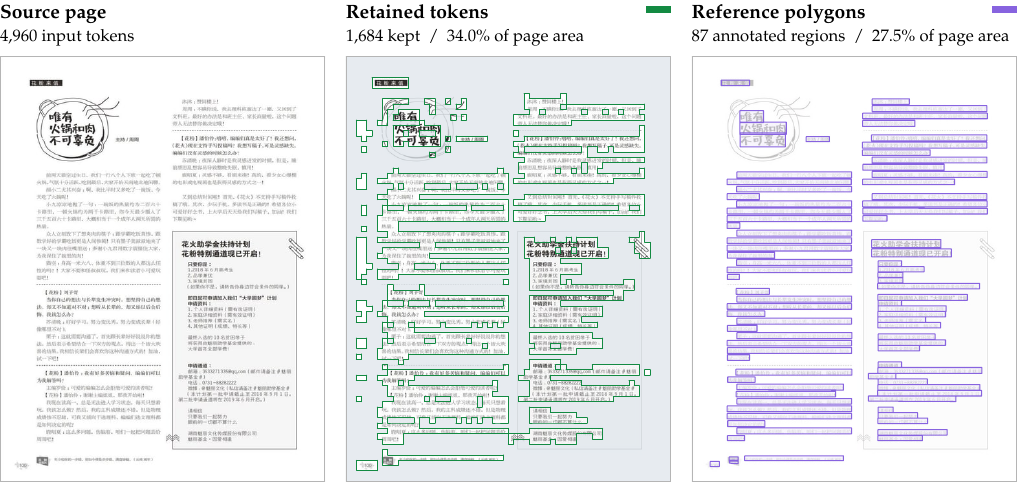}\par\vspace{1.5bp}
\captionof{figure}{A Chinese youth-magazine letters page with a boxed heading and an advertisement.}\label{fig:case_newspaper3}\par\vskip 5bp
\noindent\includegraphics[width=\linewidth]{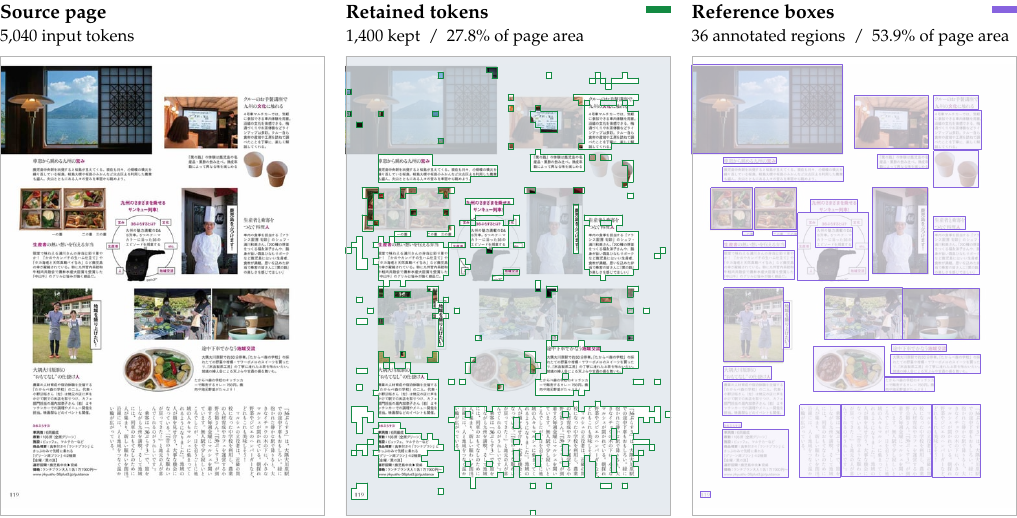}\par\vspace{1.5bp}
\captionof{figure}{A Japanese magazine page with several photographs and text.}\label{fig:case_jp_magazine3}\par\vskip 5bp
\noindent\includegraphics[width=\linewidth]{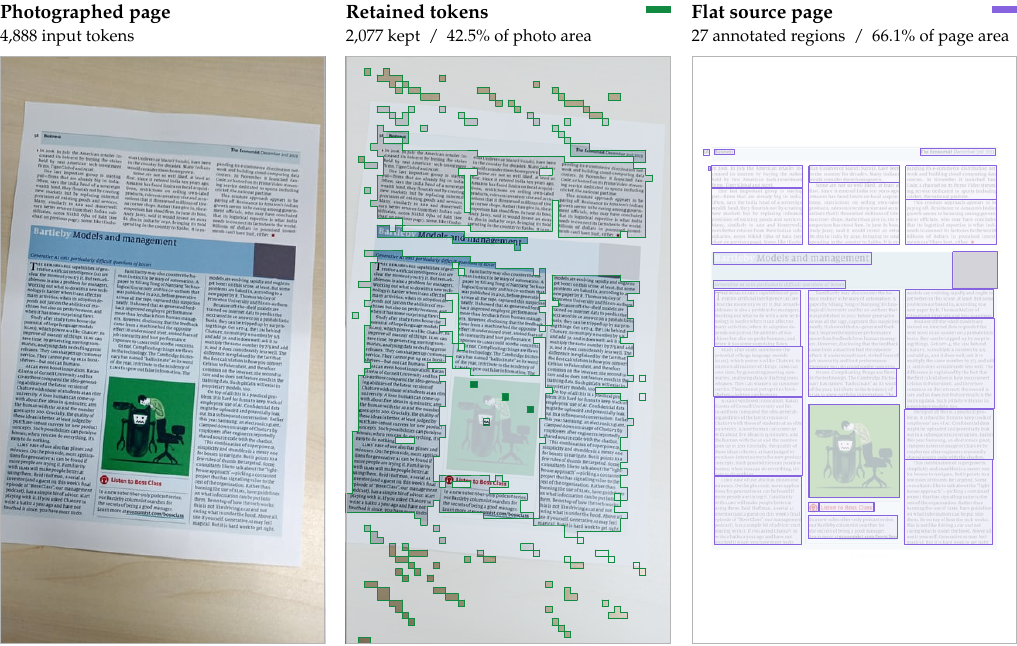}\par\vspace{1.5bp}
\captionof{figure}{An Economist magazine page with a photograph, photographed at an angle.}\label{fig:case_real5_skew7}\par\vskip 5bp
\end{minipage}\hfill
\begin{minipage}[t]{\dimexpr0.487\linewidth\relax}\vspace{0pt}
{\fontsize{8.4bp}{10bp}\selectfont\itshape Magazines (continued)}\par\vspace{1.5bp}
\noindent\includegraphics[width=\linewidth]{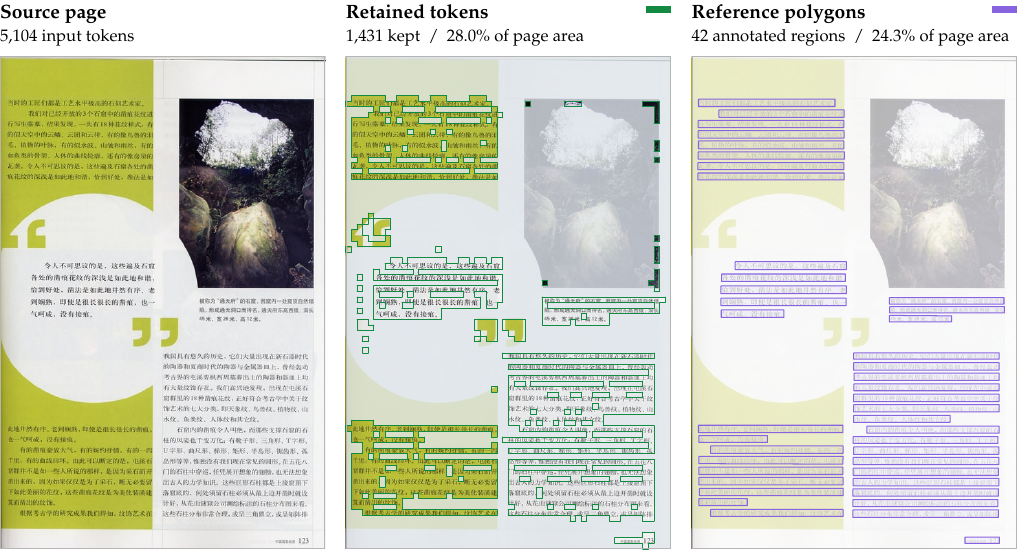}\par\vspace{1.5bp}
\captionof{figure}{A Chinese National Geographic page with a large cave photograph on the right.}\label{fig:case_natgeo2}\par\vskip 5bp
\noindent\includegraphics[width=\linewidth]{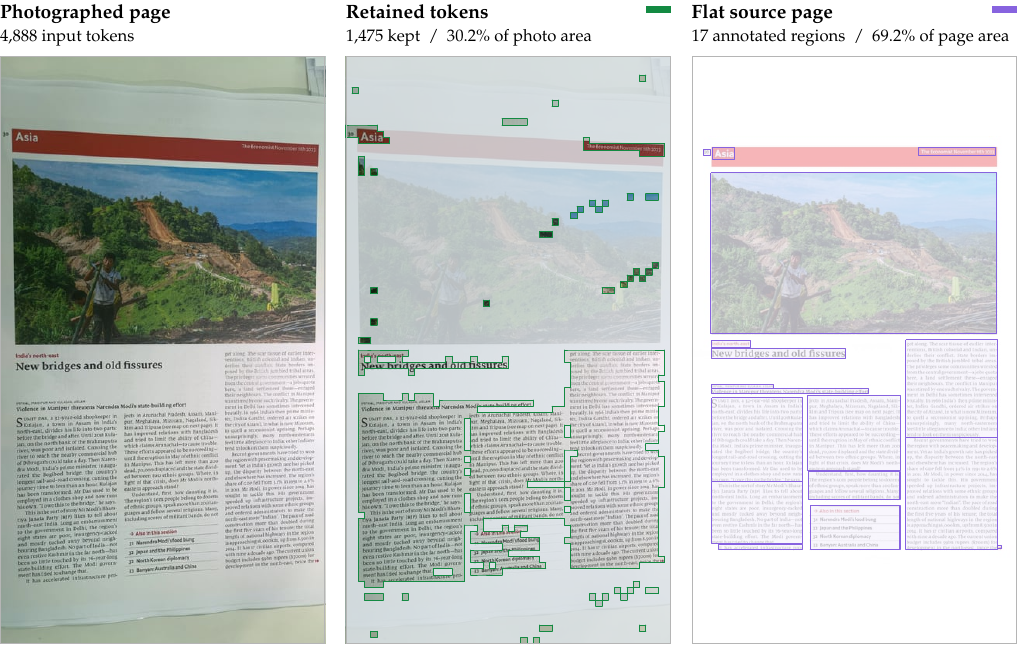}\par\vspace{1.5bp}
\captionof{figure}{An English magazine page with a landscape photograph under uneven illumination.}\label{fig:case_real5_light2}\par\vskip 5bp
{\fontsize{10bp}{12bp}\selectfont\bfseries Textbooks and study guides}\par\vspace{2bp}
\noindent\includegraphics[width=\linewidth]{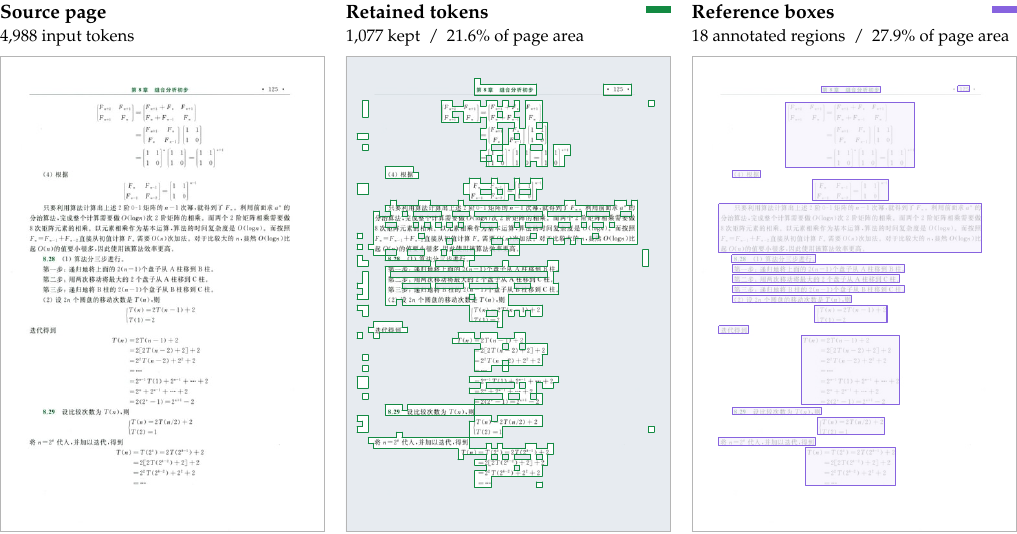}\par\vspace{1.5bp}
\captionof{figure}{A Chinese combinatorics textbook page with matrix derivations.}\label{fig:case_cn_textbook2}\par\vskip 5bp
\end{minipage}\hfill\par
\clearpage
\vspace*{8bp}
\begin{minipage}[t]{\dimexpr0.487\linewidth\relax}\vspace{0pt}
{\fontsize{8.4bp}{10bp}\selectfont\itshape Textbooks and study guides (continued)}\par\vspace{1.5bp}
\noindent\includegraphics[width=\linewidth]{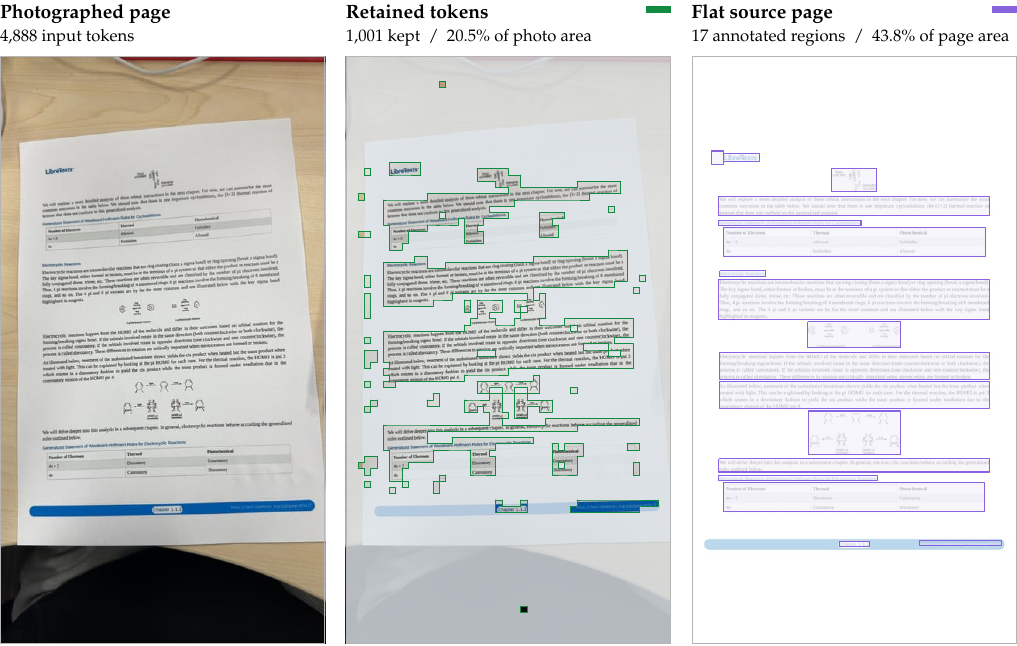}\par\vspace{1.5bp}
\captionof{figure}{An English chemistry textbook page on electrocyclic reactions, photographed at an angle.}\label{fig:case_real5_skew2}\par\vskip 5bp
\noindent\includegraphics[width=\linewidth]{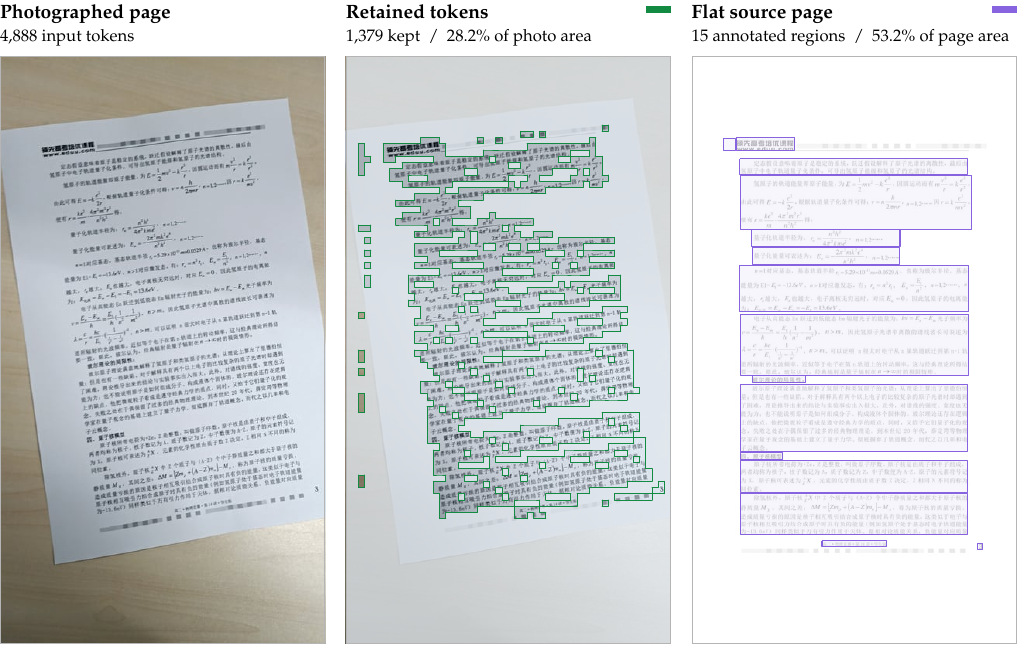}\par\vspace{1.5bp}
\captionof{figure}{A Chinese physics course handout page with dense formulas, photographed at an angle.}\label{fig:case_real5_skew5}\par\vskip 5bp
\noindent\includegraphics[width=\linewidth]{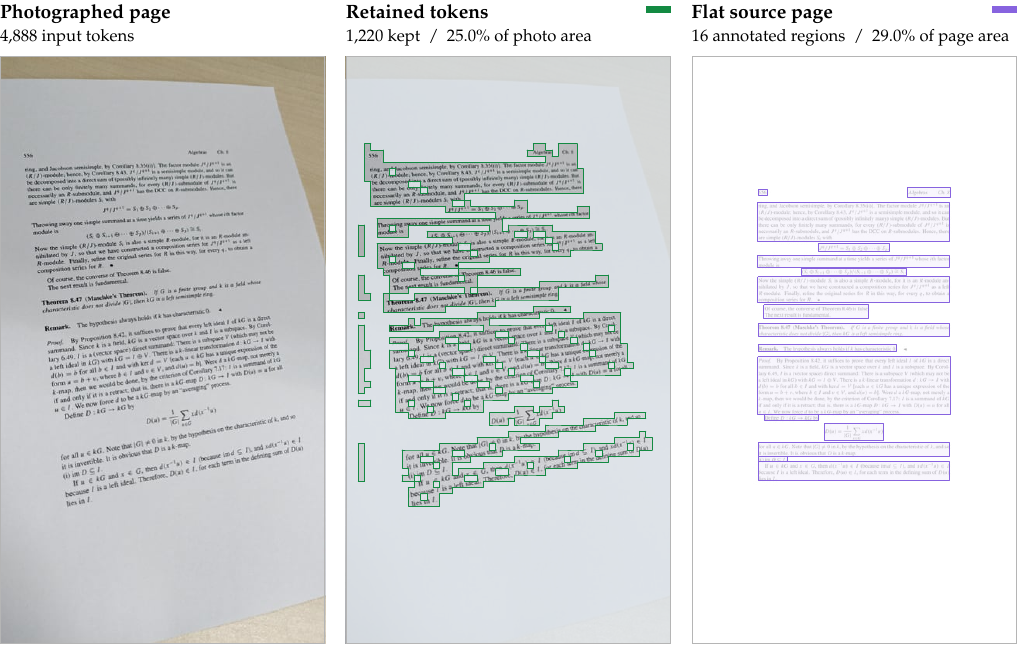}\par\vspace{1.5bp}
\captionof{figure}{An English algebra textbook page photographed at an angle.}\label{fig:case_real5_skew3}\par\vskip 5bp
\end{minipage}\hfill
\begin{minipage}[t]{\dimexpr0.487\linewidth\relax}\vspace{0pt}
{\fontsize{8.4bp}{10bp}\selectfont\itshape Textbooks and study guides (continued)}\par\vspace{1.5bp}
\noindent\includegraphics[width=\linewidth]{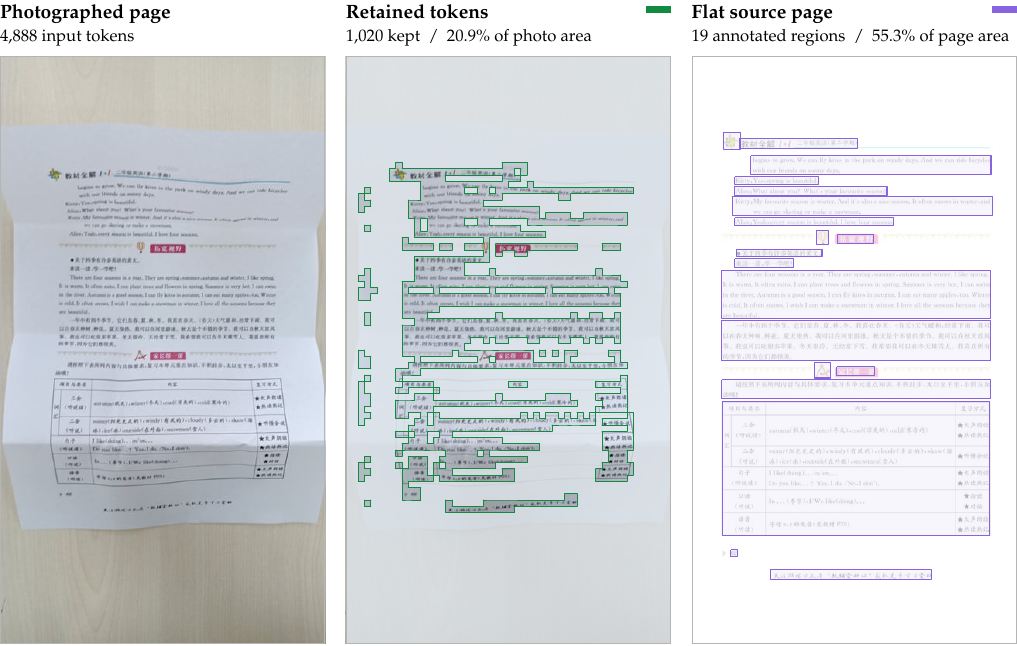}\par\vspace{1.5bp}
\captionof{figure}{A Chinese primary-school English study-guide page on a curled sheet.}\label{fig:case_real5_warp9}\par\vskip 5bp
\noindent\includegraphics[width=\linewidth]{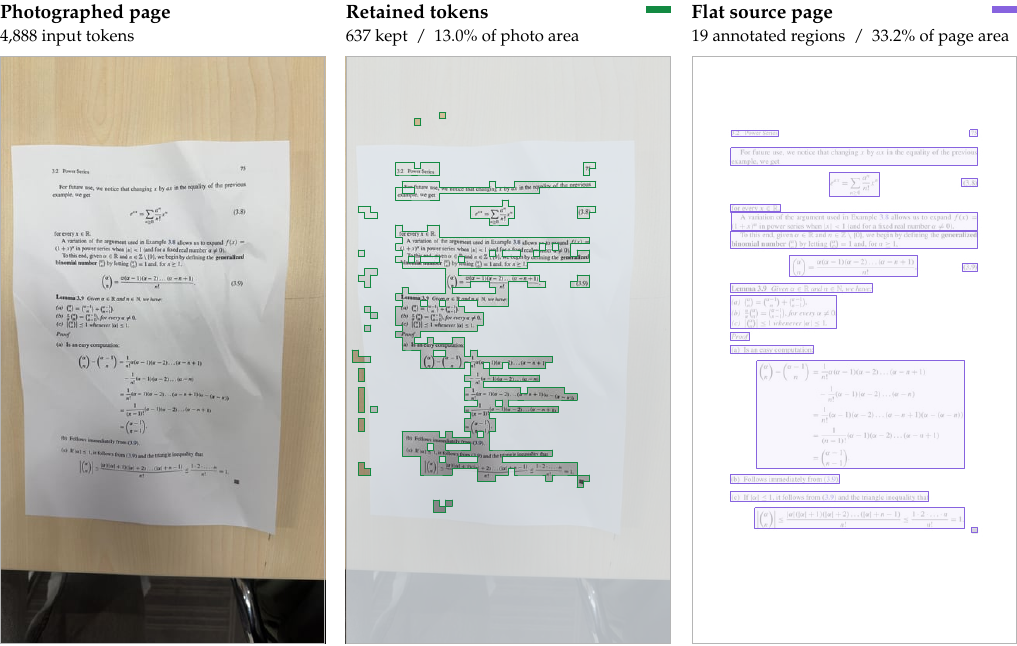}\par\vspace{1.5bp}
\captionof{figure}{An English mathematics textbook page on power series on a curled sheet.}\label{fig:case_real5_warp4}\par\vskip 5bp
\noindent\includegraphics[width=\linewidth]{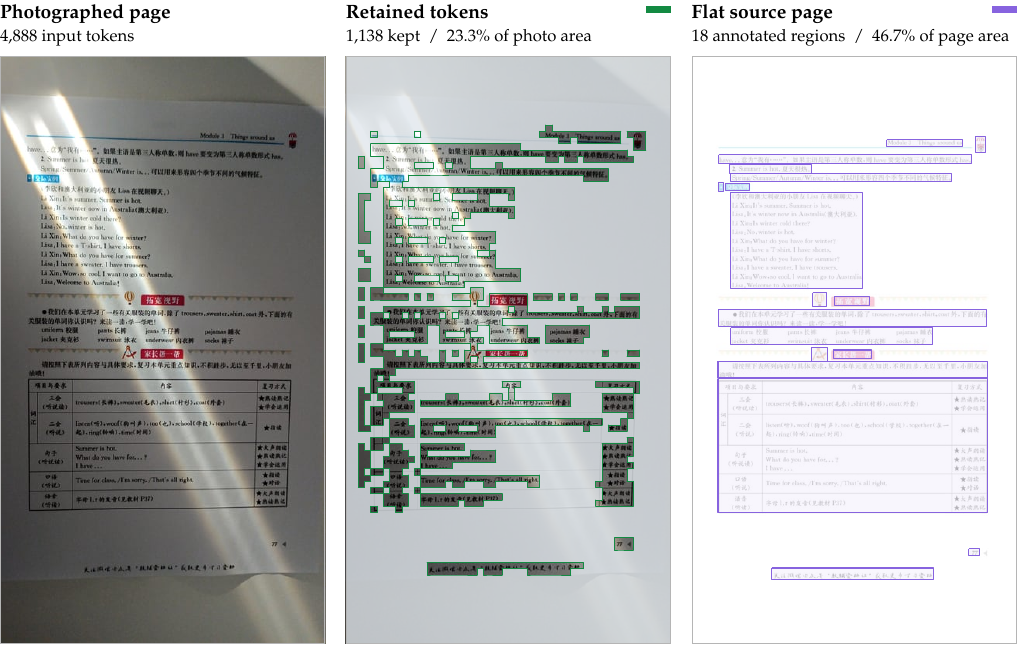}\par\vspace{1.5bp}
\captionof{figure}{A bilingual primary-school English study-guide page crossed by light streaks.}\label{fig:case_real5_light8}\par\vskip 5bp
\end{minipage}\hfill\par
\clearpage
\vspace*{8bp}
\begin{minipage}[t]{\dimexpr0.487\linewidth\relax}\vspace{0pt}
{\fontsize{8.4bp}{10bp}\selectfont\itshape Textbooks and study guides (continued)}\par\vspace{1.5bp}
\noindent\includegraphics[width=\linewidth]{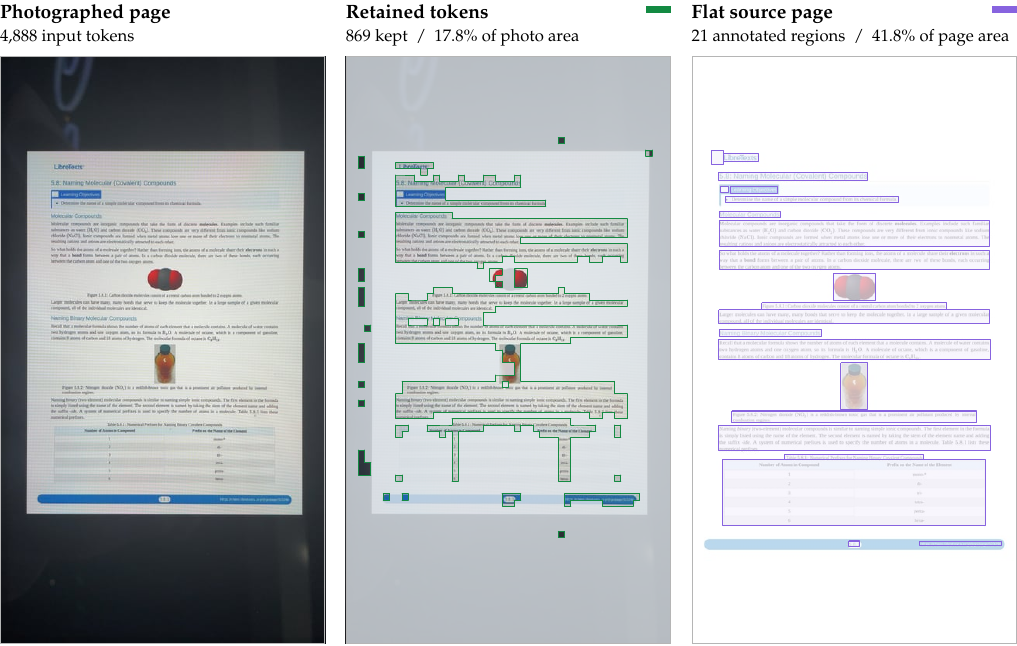}\par\vspace{1.5bp}
\captionof{figure}{An English chemistry textbook page on naming covalent compounds, photographed from a screen.}\label{fig:case_real5_screen2}\par\vskip 5bp
\noindent\includegraphics[width=\linewidth]{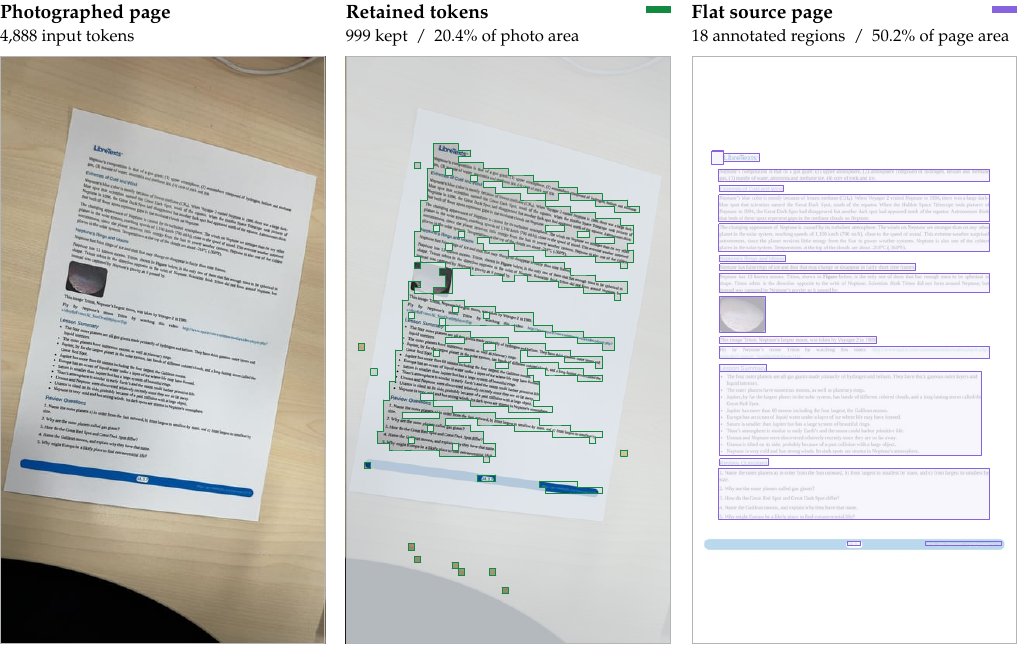}\par\vspace{1.5bp}
\captionof{figure}{An English astronomy textbook page on Neptune, photographed at an angle.}\label{fig:case_real5_skew8}\par\vskip 5bp
\noindent\includegraphics[width=\linewidth]{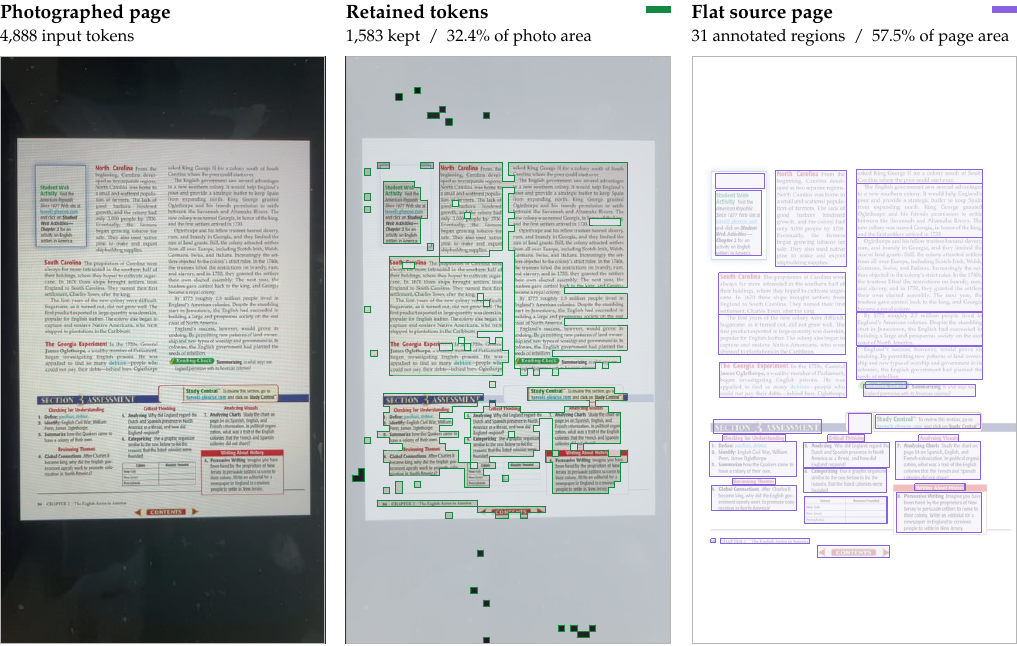}\par\vspace{1.5bp}
\captionof{figure}{An English history textbook page with a section assessment, photographed from a screen.}\label{fig:case_real5_screen6}\par\vskip 5bp
\end{minipage}\hfill
\begin{minipage}[t]{\dimexpr0.487\linewidth\relax}\vspace{0pt}
{\fontsize{10bp}{12bp}\selectfont\bfseries Examination papers and workbooks}\par\vspace{2bp}
\noindent\includegraphics[width=\linewidth]{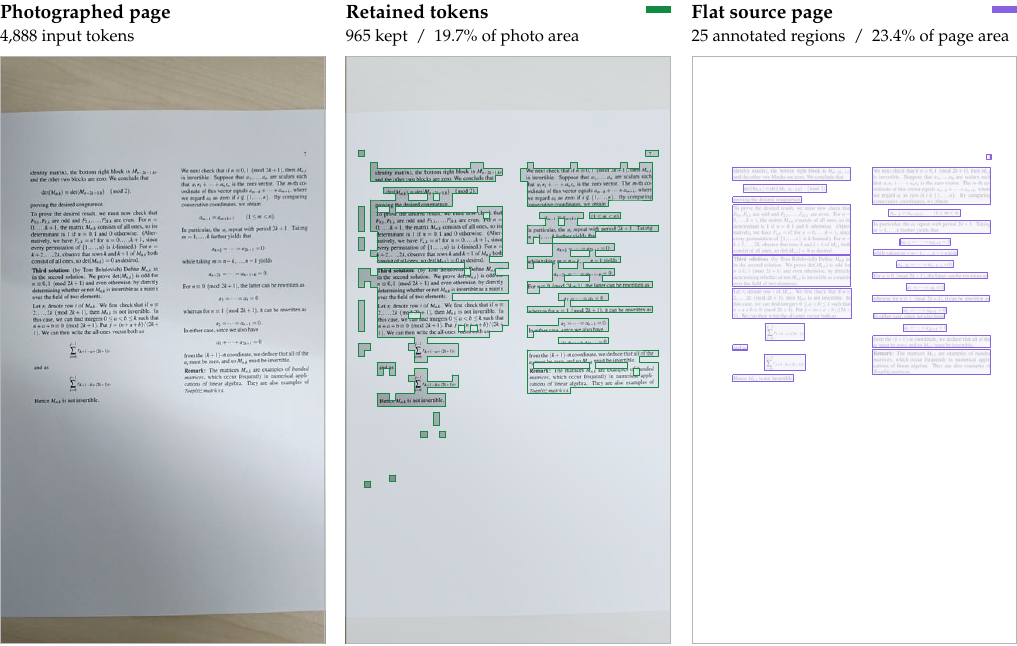}\par\vspace{1.5bp}
\captionof{figure}{A page of mathematics competition solutions photographed at an angle.}\label{fig:case_real5_skew9}\par\vskip 5bp
\noindent\includegraphics[width=\linewidth]{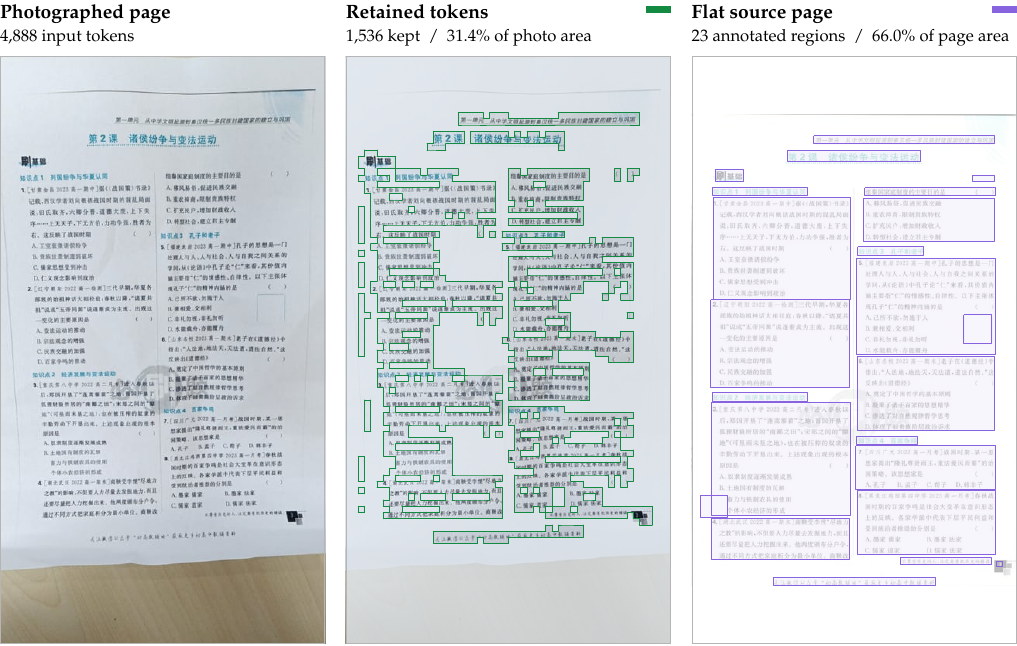}\par\vspace{1.5bp}
\captionof{figure}{A Chinese history workbook page of multiple-choice exercises on a curled sheet.}\label{fig:case_real5_warp8}\par\vskip 5bp
\noindent\includegraphics[width=\linewidth]{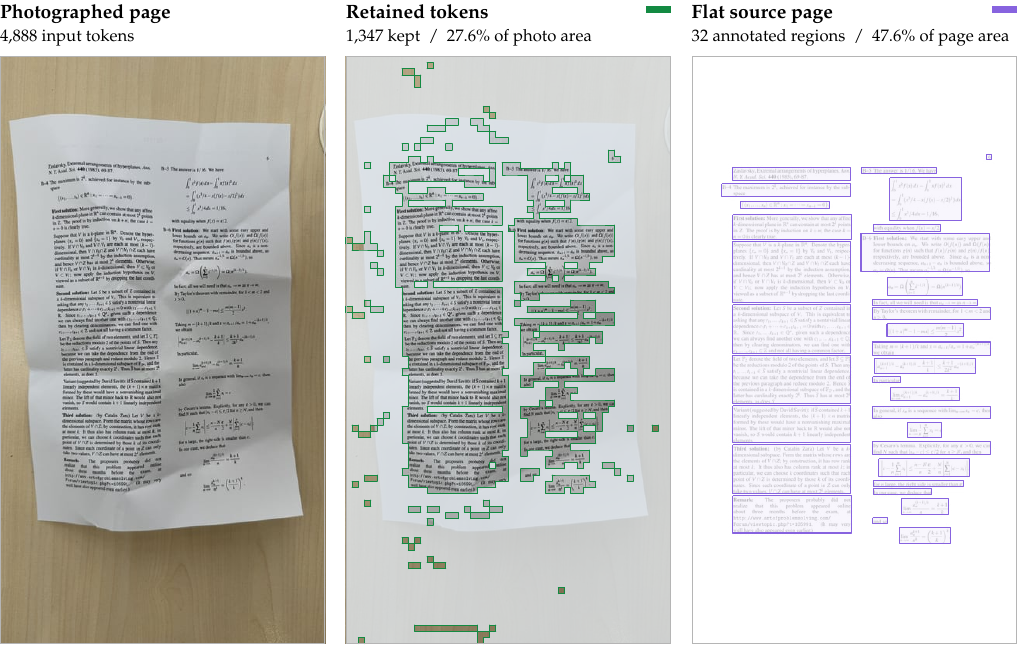}\par\vspace{1.5bp}
\captionof{figure}{A page of mathematics competition solutions on a curled sheet.}\label{fig:case_real5_warp3}\par\vskip 5bp
\end{minipage}\hfill\par
\clearpage
\vspace*{8bp}
\begin{minipage}[t]{\dimexpr0.487\linewidth\relax}\vspace{0pt}
{\fontsize{8.4bp}{10bp}\selectfont\itshape Examination papers and workbooks (continued)}\par\vspace{1.5bp}
\noindent\includegraphics[width=\linewidth]{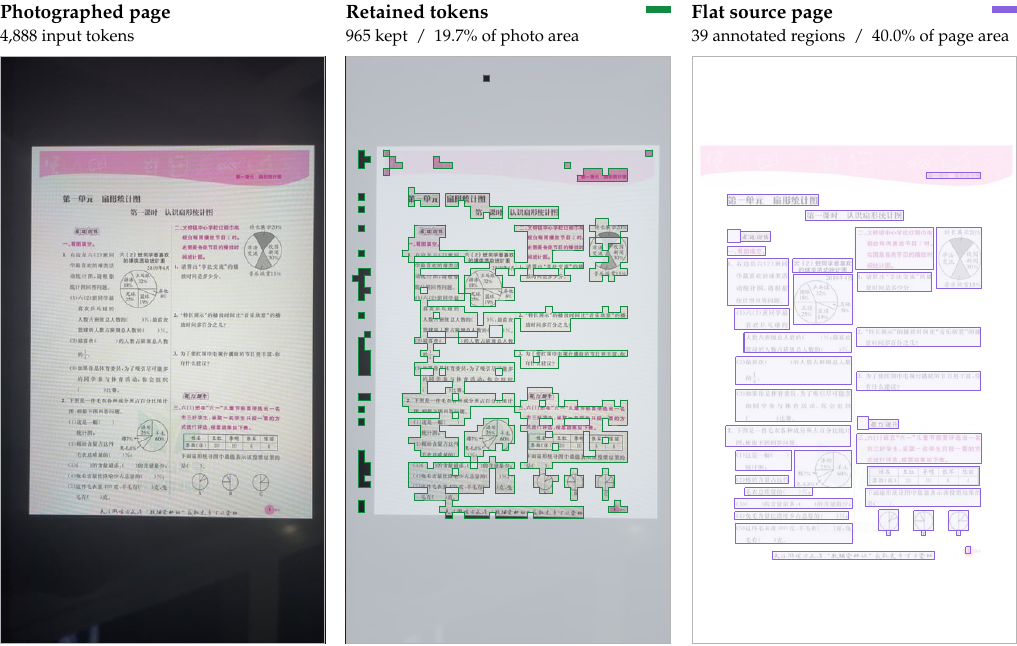}\par\vspace{1.5bp}
\captionof{figure}{A Chinese primary-school mathematics workbook page photographed from a screen.}\label{fig:case_real5_screen7}\par\vskip 5bp
\noindent\includegraphics[width=\linewidth]{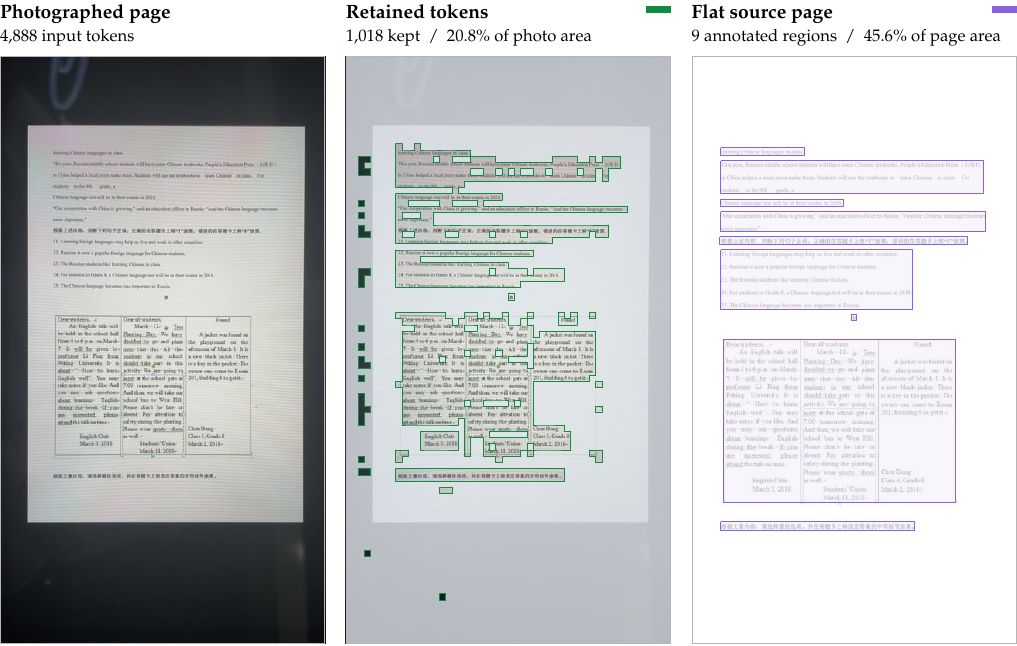}\par\vspace{1.5bp}
\captionof{figure}{An English reading examination paper with a notices table, photographed from a screen.}\label{fig:case_real5_screen3}\par\vskip 5bp
\noindent\includegraphics[width=\linewidth]{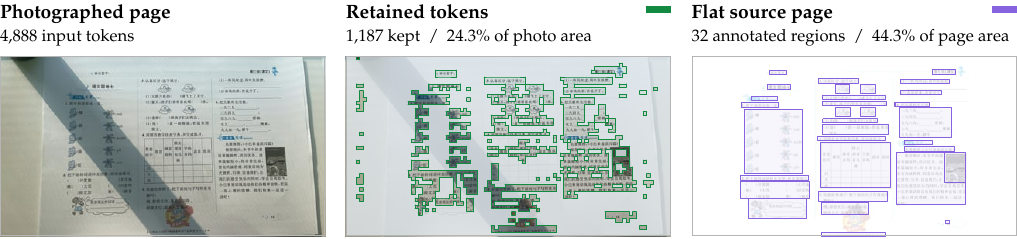}\par\vspace{1.5bp}
\captionof{figure}{A Chinese primary-school language workbook page under a hard shadow.}\label{fig:case_real5_light3}\par\vskip 5bp
\noindent\includegraphics[width=\linewidth]{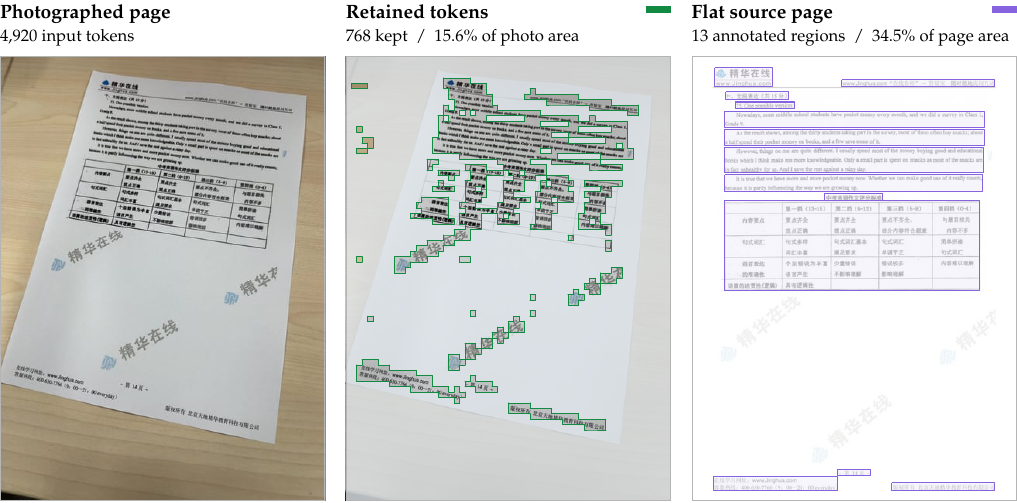}\par\vspace{1.5bp}
\captionof{figure}{An English writing test sheet with a Chinese scoring table, photographed at an angle.}\label{fig:case_real5_skew4}\par\vskip 5bp
\end{minipage}\hfill
\begin{minipage}[t]{\dimexpr0.487\linewidth\relax}\vspace{0pt}
{\fontsize{8.4bp}{10bp}\selectfont\itshape Examination papers and workbooks (continued)}\par\vspace{1.5bp}
\noindent\includegraphics[width=\linewidth]{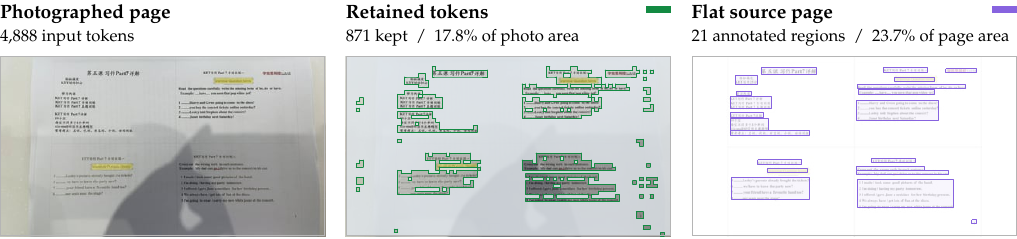}\par\vspace{1.5bp}
\captionof{figure}{An English writing worksheet under a hand shadow.}\label{fig:case_real5_light5}\par\vskip 5bp
\noindent\includegraphics[width=\linewidth]{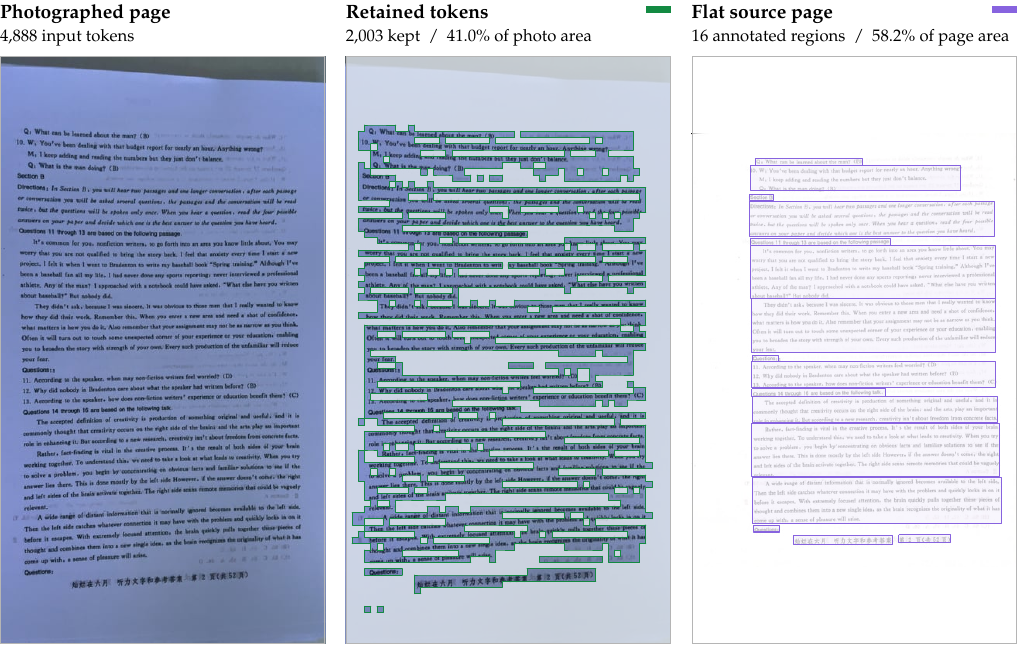}\par\vspace{1.5bp}
\captionof{figure}{An English listening examination paper under uneven illumination.}\label{fig:case_real5_light7}\par\vskip 5bp
{\fontsize{10bp}{12bp}\selectfont\bfseries Academic journal pages}\par\vspace{2bp}
\noindent\includegraphics[width=\linewidth]{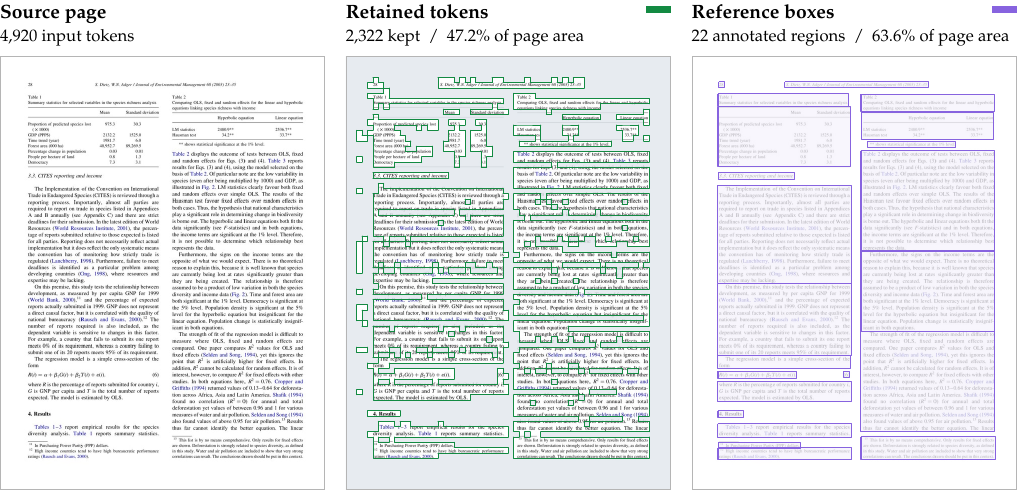}\par\vspace{1.5bp}
\captionof{figure}{An academic journal page with two regression tables and an equation.}\label{fig:case_en_academic2}\par\vskip 5bp
\noindent\includegraphics[width=\linewidth]{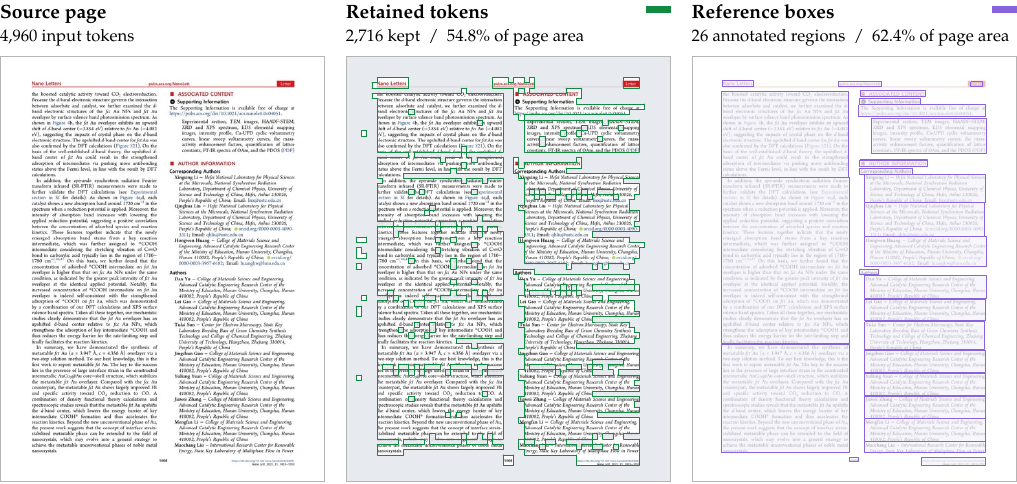}\par\vspace{1.5bp}
\captionof{figure}{The closing page of a Nano Letters paper with the author list and affiliations.}\label{fig:case_en_table2}\par\vskip 5bp
\end{minipage}\hfill\par
\clearpage
\vspace*{8bp}
\begin{minipage}[t]{\dimexpr0.487\linewidth\relax}\vspace{0pt}
{\fontsize{8.4bp}{10bp}\selectfont\itshape Academic journal pages (continued)}\par\vspace{1.5bp}
\noindent\includegraphics[width=\linewidth]{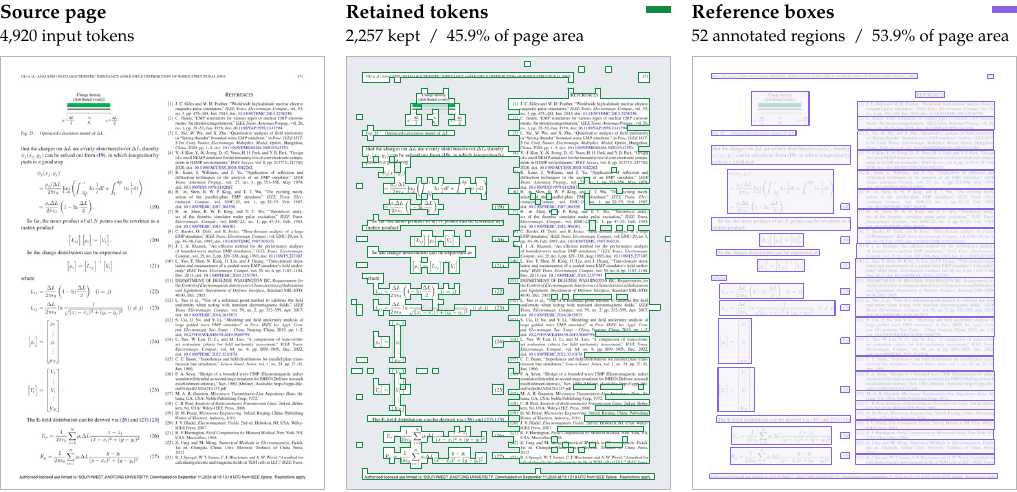}\par\vspace{1.5bp}
\captionof{figure}{A two-column IEEE Transactions journal page with equations and references.}\label{fig:case_en_mag3}\par\vskip 5bp
\noindent\includegraphics[width=\linewidth]{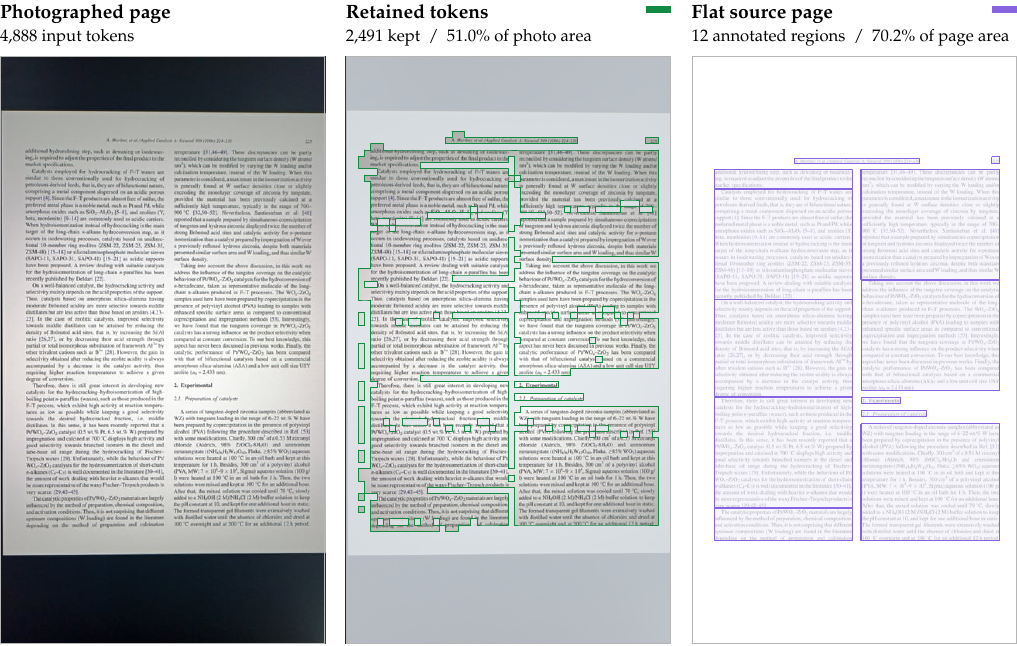}\par\vspace{1.5bp}
\captionof{figure}{An English chemistry journal paper page photographed from a screen.}\label{fig:case_real5_screen8}\par\vskip 5bp
\noindent\includegraphics[width=\linewidth]{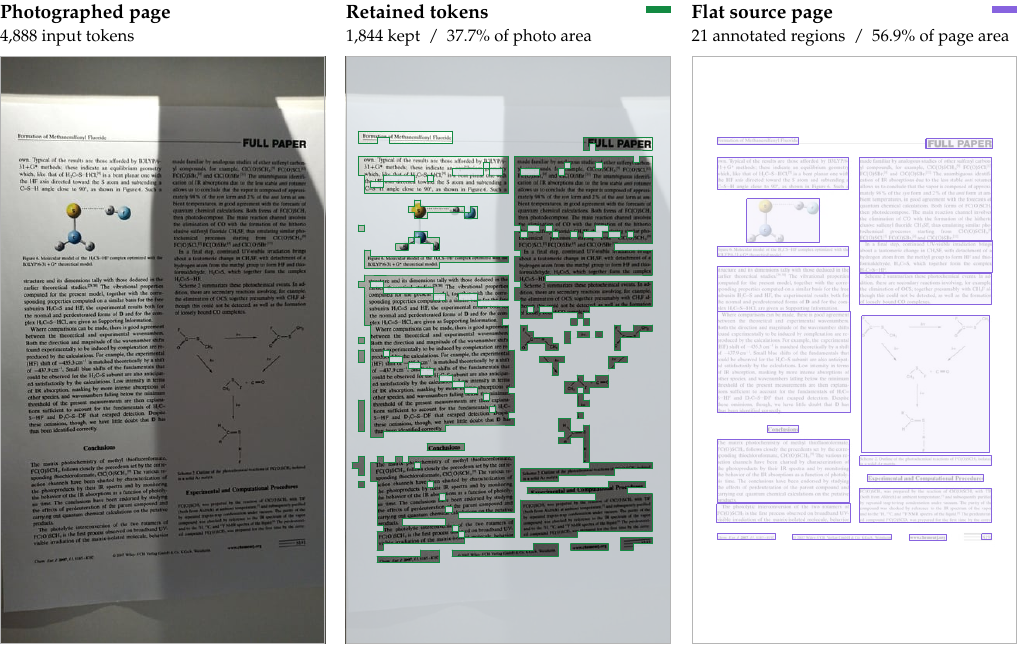}\par\vspace{1.5bp}
\captionof{figure}{An English chemistry journal paper page under uneven illumination.}\label{fig:case_real5_light1}\par\vskip 5bp
\end{minipage}\hfill
\begin{minipage}[t]{\dimexpr0.487\linewidth\relax}\vspace{0pt}
{\fontsize{10bp}{12bp}\selectfont\bfseries Journal pages dominated by a figure}\par\vspace{2bp}
\noindent\includegraphics[width=\linewidth]{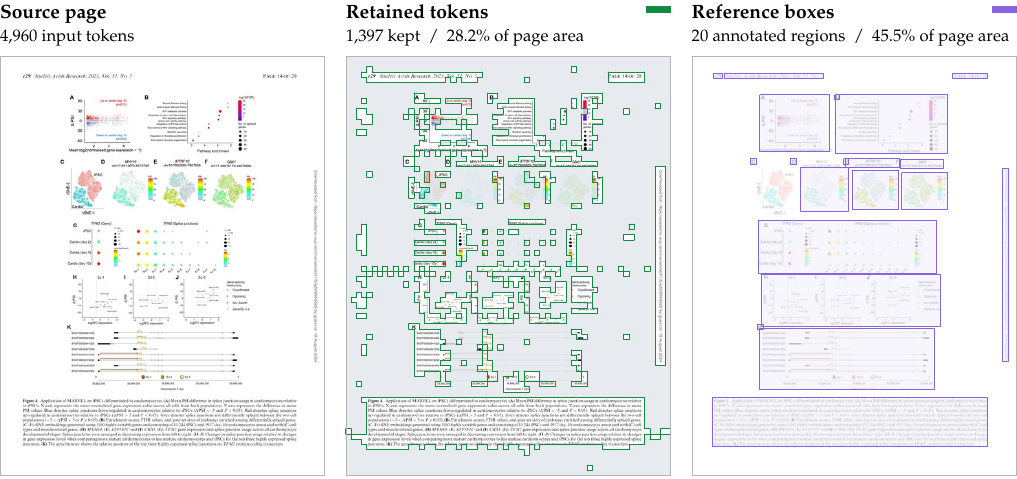}\par\vspace{1.5bp}
\captionof{figure}{A Nucleic Acids Research page filled by one multi-panel figure.}\label{fig:case_manga1}\par\vskip 5bp
\noindent\includegraphics[width=\linewidth]{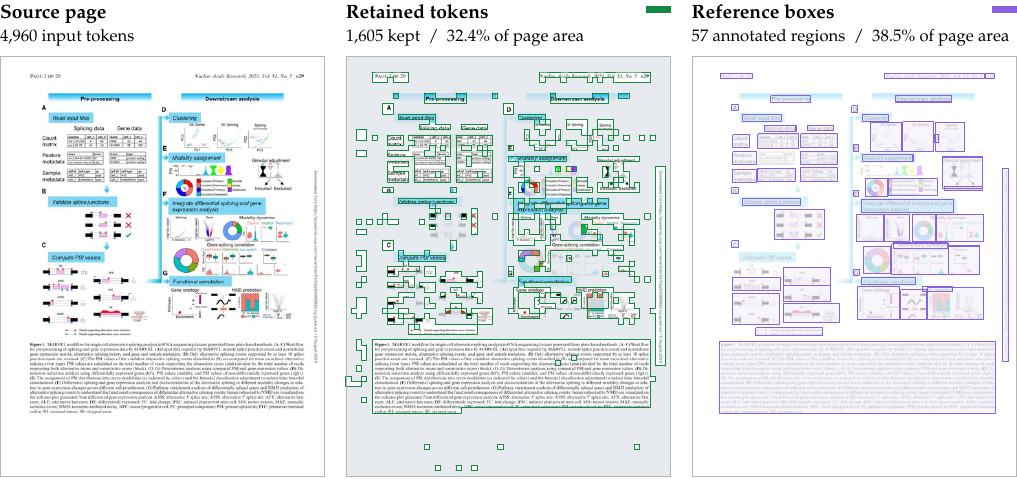}\par\vspace{1.5bp}
\captionof{figure}{A Nucleic Acids Research page with a large schematic workflow figure.}\label{fig:case_manga6}\par\vskip 5bp
{\fontsize{10bp}{12bp}\selectfont\bfseries Typeset formulas}\par\vspace{2bp}
\noindent\includegraphics[width=\linewidth]{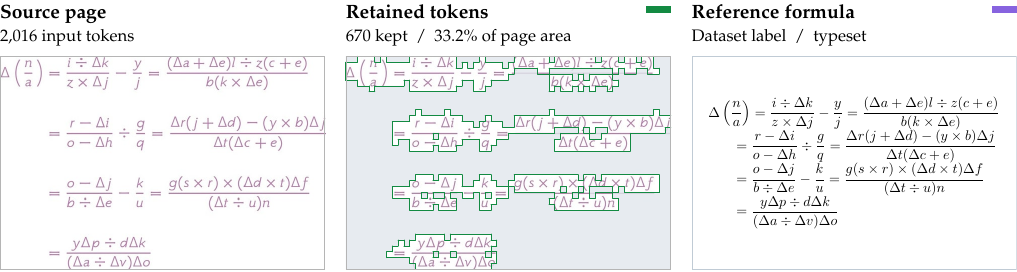}\par\vspace{1.5bp}
\captionof{figure}{A four-line typeset derivation with nested fractions.}\label{fig:case_formula1}\par\vskip 5bp
\noindent\includegraphics[width=\linewidth]{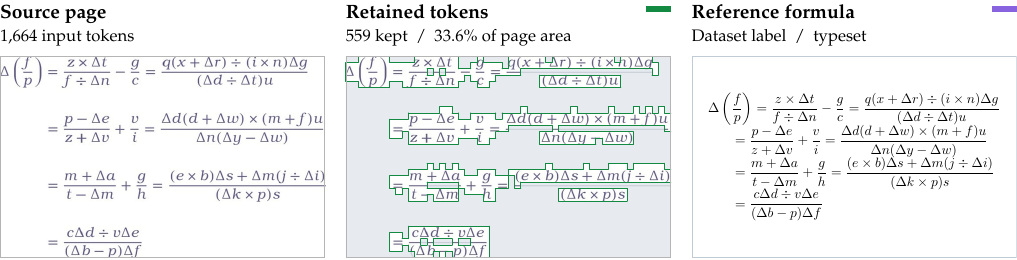}\par\vspace{1.5bp}
\captionof{figure}{A four-line typeset derivation with fractional products.}\label{fig:case_formula2}\par\vskip 5bp
{\fontsize{10bp}{12bp}\selectfont\bfseries Encyclopedias and reference works}\par\vspace{2bp}
\noindent\includegraphics[width=\linewidth]{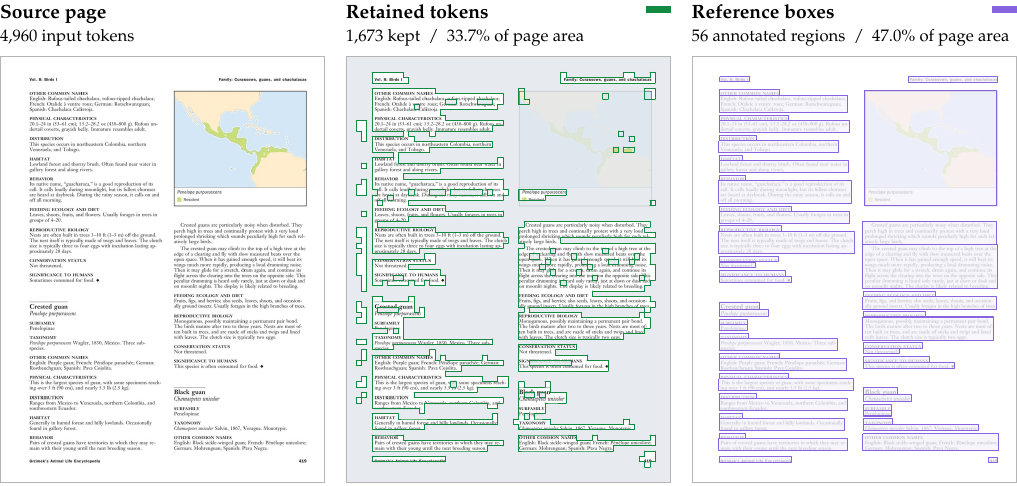}\par\vspace{1.5bp}
\captionof{figure}{An animal encyclopedia page with a range map on the right.}\label{fig:case_en_mixed1}\par\vskip 5bp
\end{minipage}\hfill\par
\clearpage
\vspace*{8bp}
\begin{minipage}[t]{\dimexpr0.487\linewidth\relax}\vspace{0pt}
{\fontsize{8.4bp}{10bp}\selectfont\itshape Encyclopedias and reference works (continued)}\par\vspace{1.5bp}
\noindent\includegraphics[width=\linewidth]{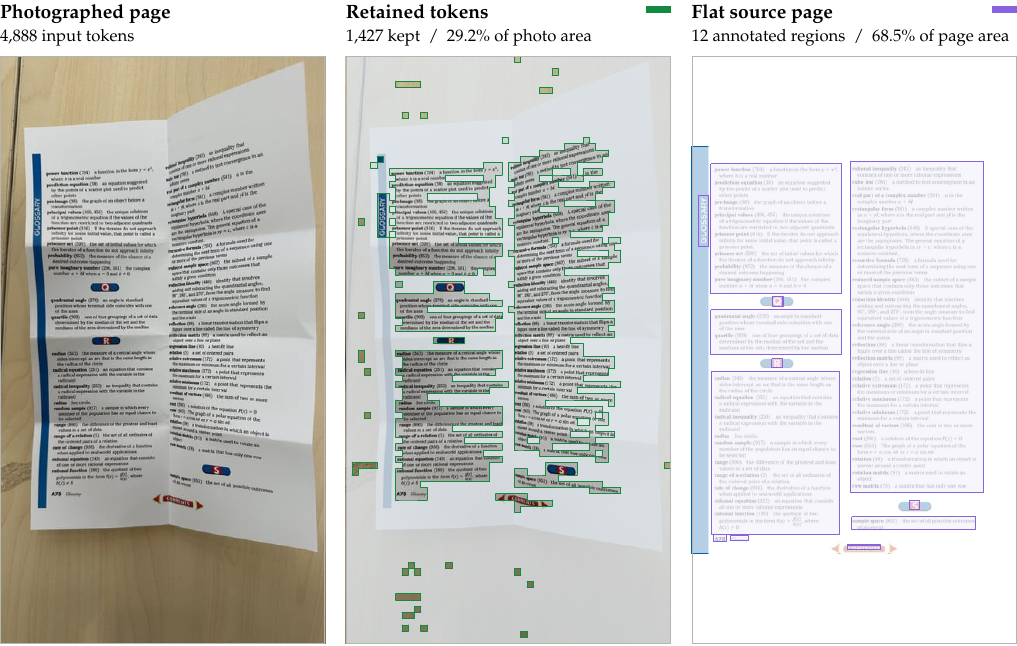}\par\vspace{1.5bp}
\captionof{figure}{An English mathematics glossary page on a curled sheet.}\label{fig:case_real5_warp7}\par\vskip 5bp
\noindent\includegraphics[width=\linewidth]{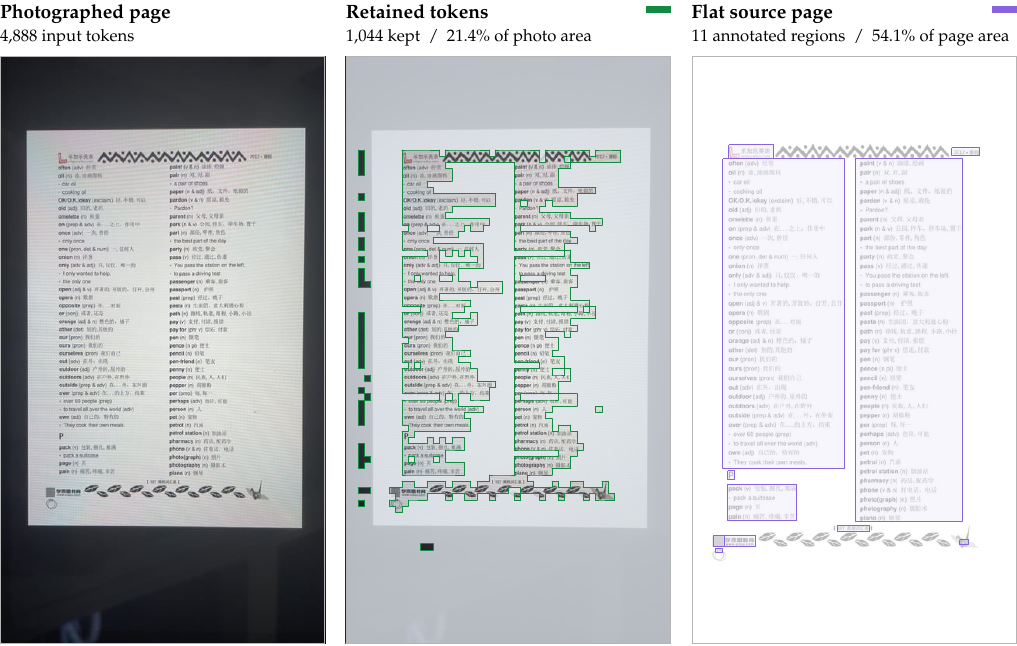}\par\vspace{1.5bp}
\captionof{figure}{A bilingual English-Chinese vocabulary list photographed from a screen.}\label{fig:case_real5_screen9}\par\vskip 5bp
\noindent\includegraphics[width=\linewidth]{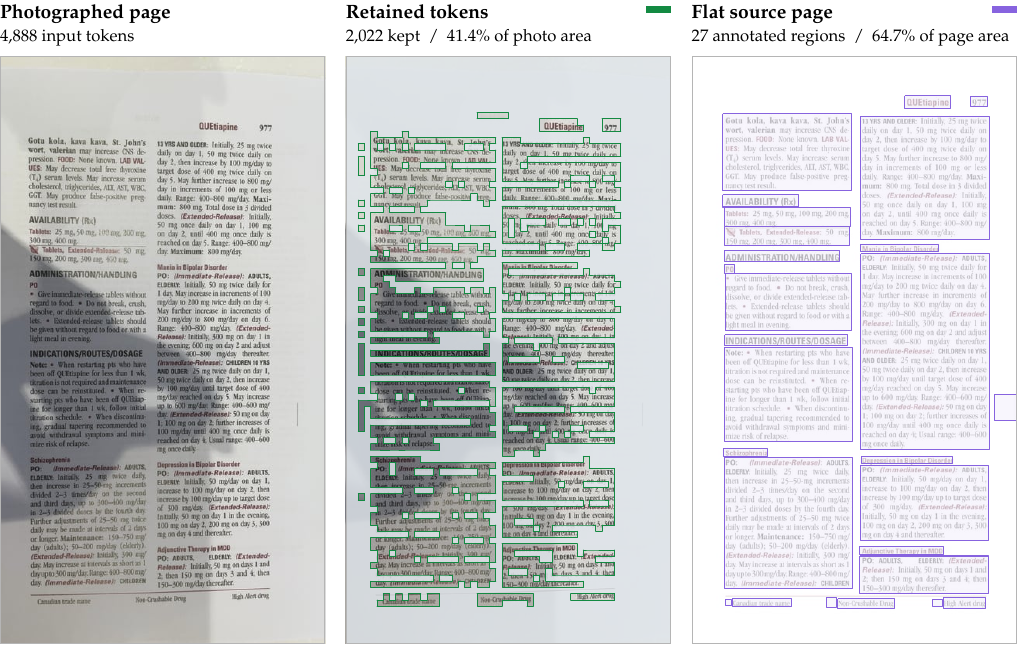}\par\vspace{1.5bp}
\captionof{figure}{A two-column drug reference page under uneven illumination.}\label{fig:case_real5_light6}\par\vskip 5bp
\end{minipage}\hfill
\begin{minipage}[t]{\dimexpr0.487\linewidth\relax}\vspace{0pt}
{\fontsize{10bp}{12bp}\selectfont\bfseries Research reports}\par\vspace{2bp}
\noindent\includegraphics[width=\linewidth]{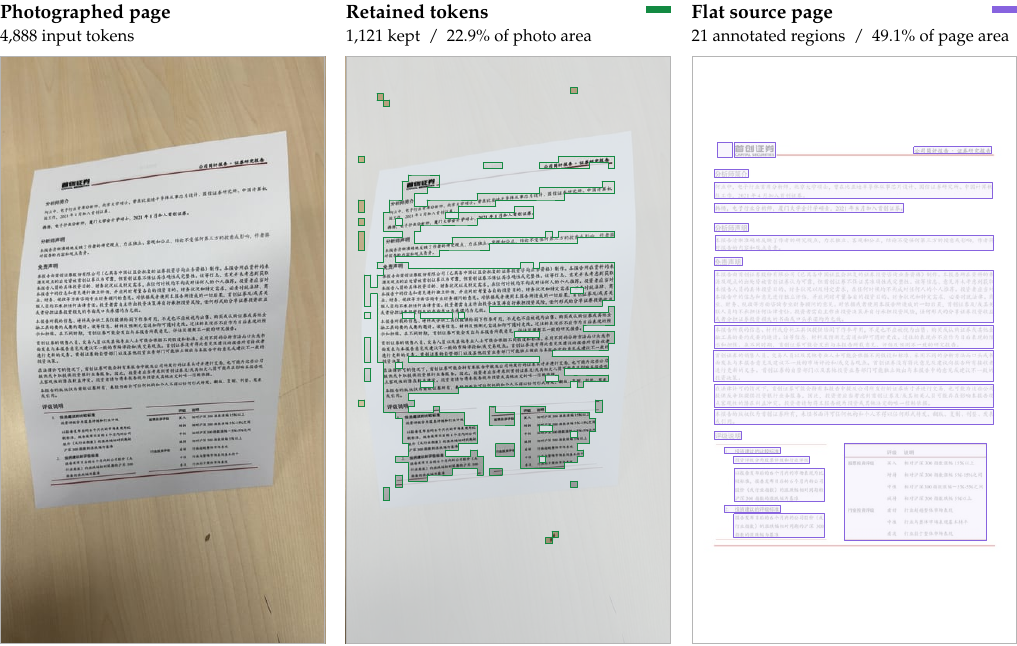}\par\vspace{1.5bp}
\captionof{figure}{A Chinese securities research report page with tables on a curled sheet.}\label{fig:case_real5_warp1}\par\vskip 5bp
\noindent\includegraphics[width=\linewidth]{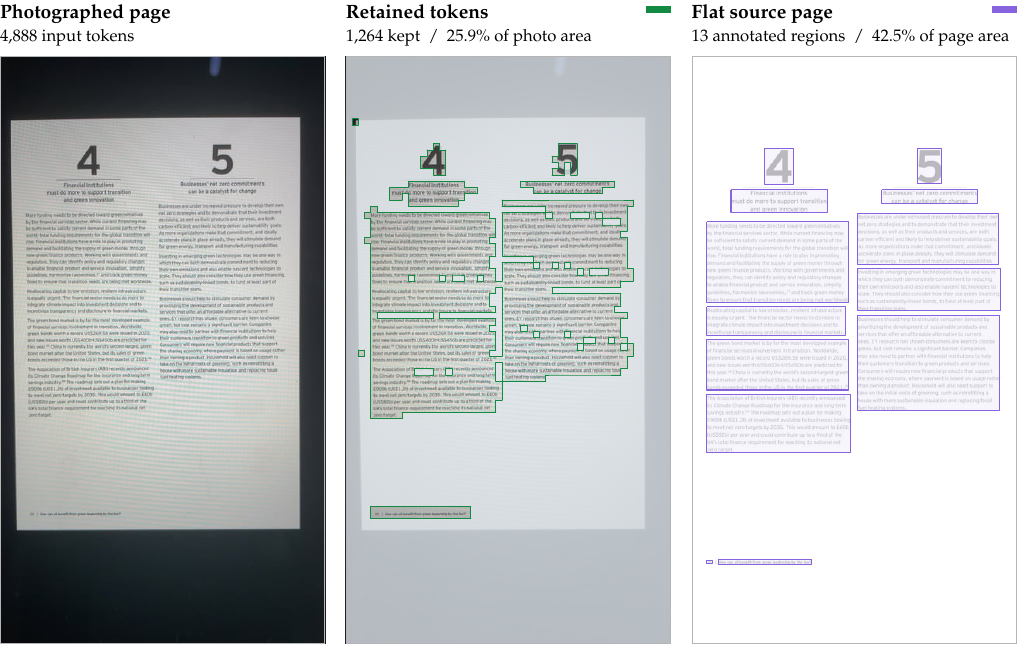}\par\vspace{1.5bp}
\captionof{figure}{An English report page with two numbered sections, photographed from a screen.}\label{fig:case_real5_screen5}\par\vskip 5bp
\noindent\includegraphics[width=\linewidth]{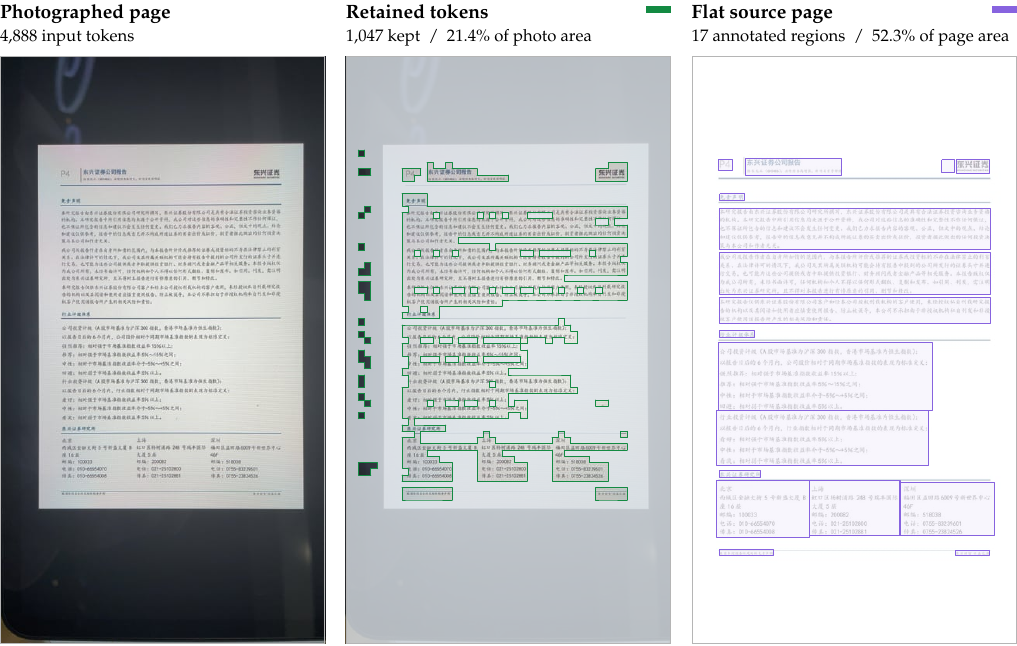}\par\vspace{1.5bp}
\captionof{figure}{A Chinese securities research report page photographed from a screen.}\label{fig:case_real5_screen4}\par\vskip 5bp
\end{minipage}\hfill\par
\clearpage
\vspace*{8bp}
\begin{minipage}[t]{\dimexpr0.487\linewidth\relax}\vspace{0pt}
{\fontsize{10bp}{12bp}\selectfont\bfseries Presentation slides}\par\vspace{2bp}
\noindent\includegraphics[width=\linewidth]{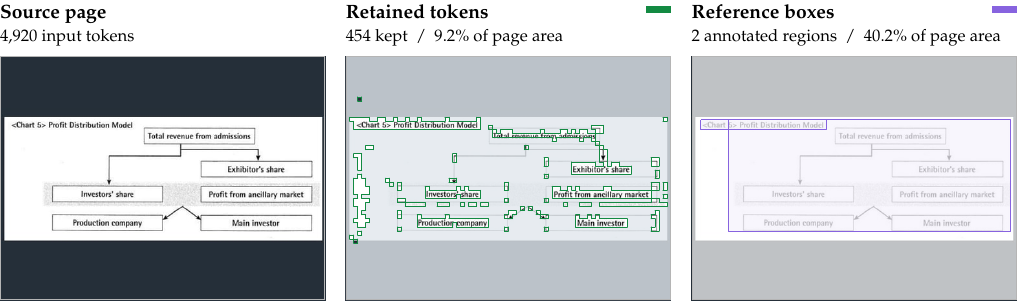}\par\vspace{1.5bp}
\captionof{figure}{A dark presentation slide with a profit-distribution flowchart.}\label{fig:case_infographic2}\par\vskip 5bp
\noindent\includegraphics[width=\linewidth]{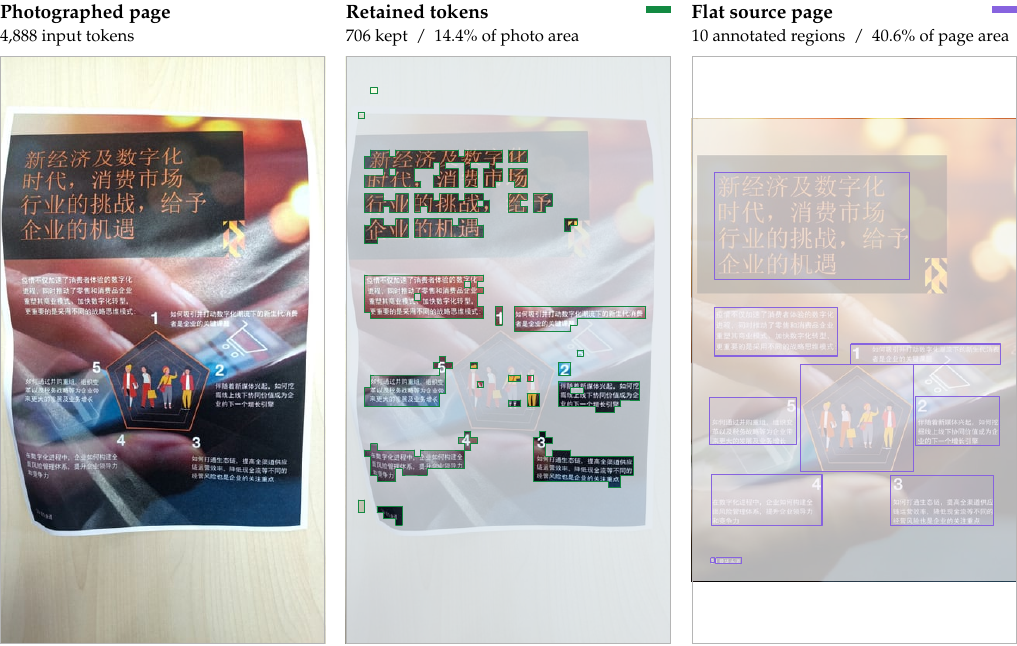}\par\vspace{1.5bp}
\captionof{figure}{A Chinese presentation slide on a curled sheet.}\label{fig:case_real5_warp5}\par\vskip 5bp
\noindent\includegraphics[width=\linewidth]{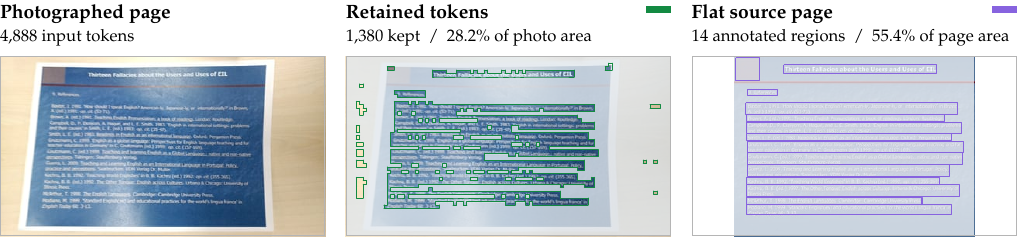}\par\vspace{1.5bp}
\captionof{figure}{An English presentation slide listing references on a curled sheet.}\label{fig:case_real5_warp6}\par\vskip 5bp
{\fontsize{10bp}{12bp}\selectfont\bfseries Official gazettes}\par\vspace{2bp}
\noindent\includegraphics[width=\linewidth]{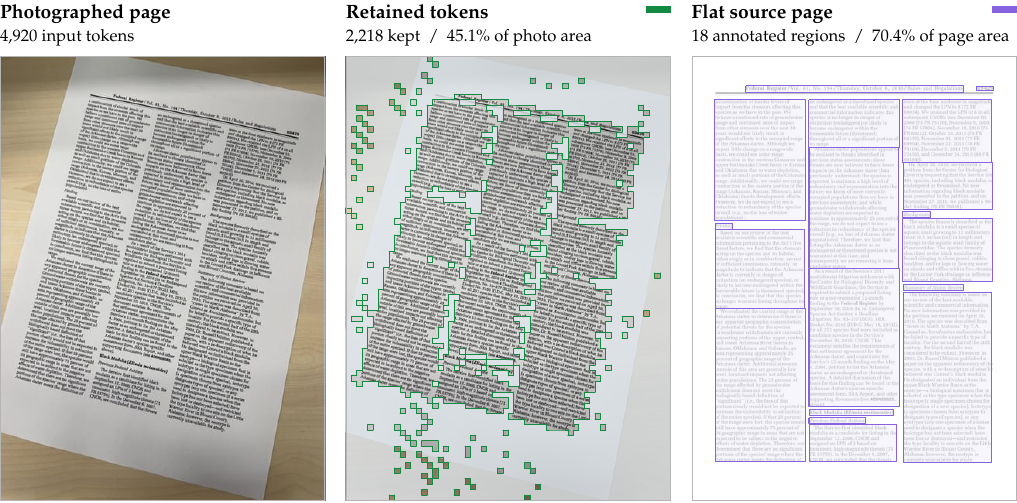}\par\vspace{1.5bp}
\captionof{figure}{A page of the US Federal Register photographed at an angle.}\label{fig:case_real5_skew6}\par\vskip 5bp
\end{minipage}\hfill
\begin{minipage}[t]{\dimexpr0.487\linewidth\relax}\vspace{0pt}
{\fontsize{8.4bp}{10bp}\selectfont\itshape Official gazettes (continued)}\par\vspace{1.5bp}
\noindent\includegraphics[width=\linewidth]{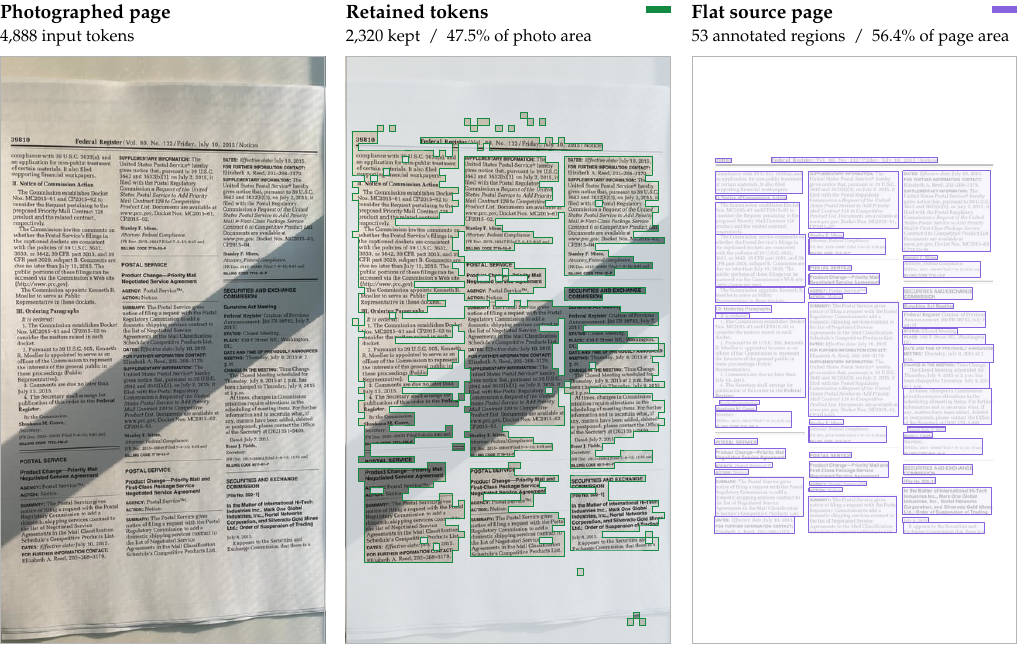}\par\vspace{1.5bp}
\captionof{figure}{A page of the US Federal Register under uneven illumination.}\label{fig:case_real5_light9}\par\vskip 5bp
{\fontsize{10bp}{12bp}\selectfont\bfseries Handwriting}\par\vspace{2bp}
\noindent\includegraphics[width=\linewidth]{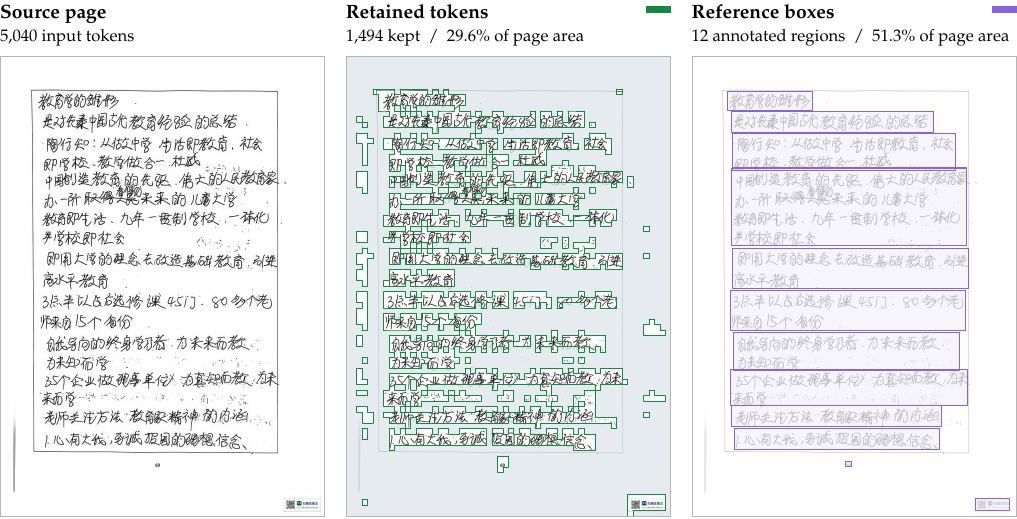}\par\vspace{1.5bp}
\captionof{figure}{A page of handwritten Chinese lecture notes.}\label{fig:case_handwrite1}\par\vskip 5bp
\noindent\includegraphics[width=\linewidth]{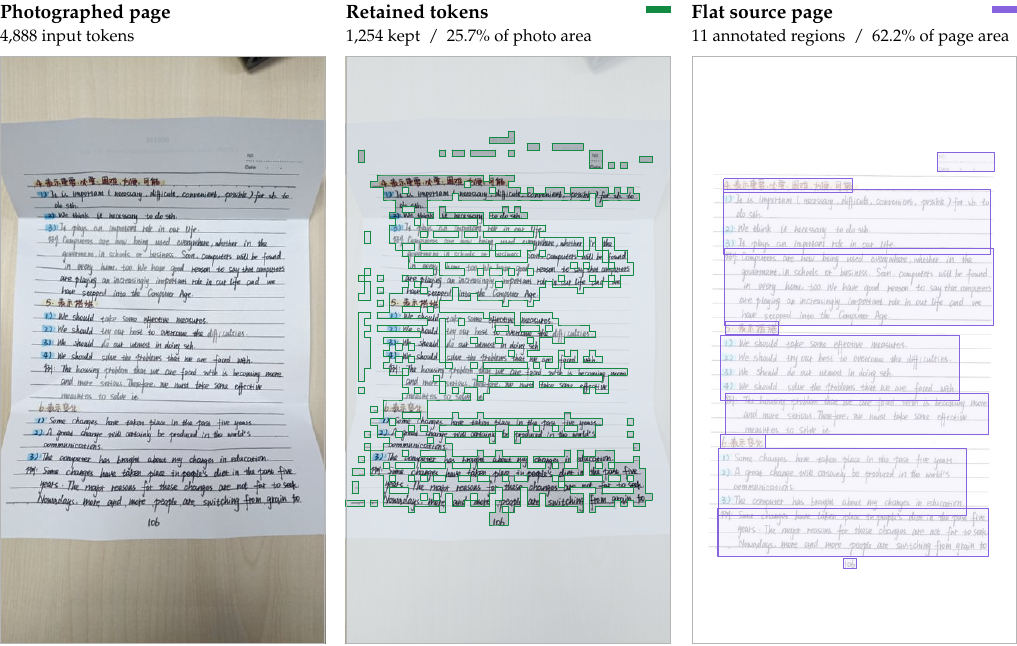}\par\vspace{1.5bp}
\captionof{figure}{A page of bilingual handwritten notes on a curled sheet.}\label{fig:case_real5_warp2}\par\vskip 5bp
\end{minipage}\hfill\par
\clearpage
\vspace*{8bp}
\begin{minipage}[t]{\dimexpr0.487\linewidth\relax}\vspace{0pt}
{\fontsize{8.4bp}{10bp}\selectfont\itshape Handwriting (continued)}\par\vspace{1.5bp}
\noindent\includegraphics[width=\linewidth]{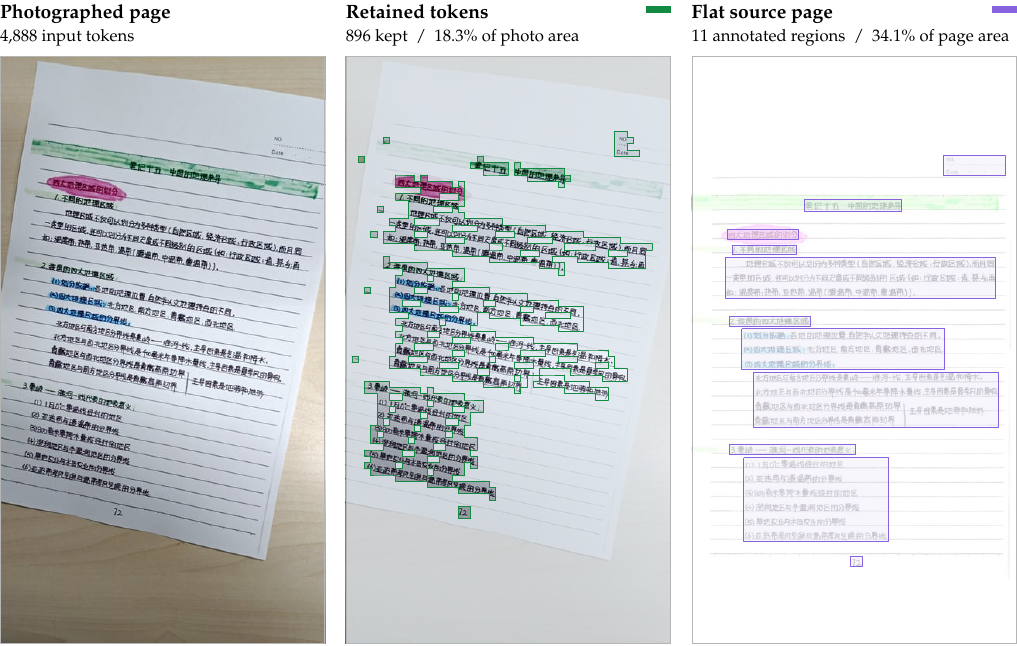}\par\vspace{1.5bp}
\captionof{figure}{A page of handwritten Chinese notes photographed at an angle.}\label{fig:case_real5_skew1}\par\vskip 5bp
\noindent\includegraphics[width=\linewidth]{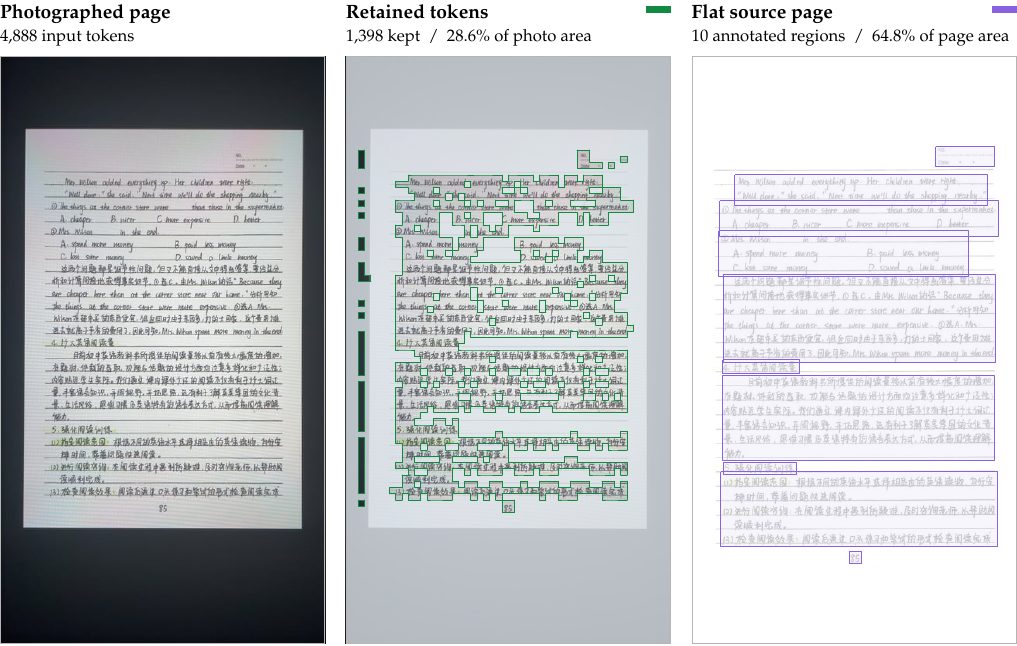}\par\vspace{1.5bp}
\captionof{figure}{A page of handwritten bilingual notes photographed from a screen.}\label{fig:case_real5_screen1}\par\vskip 5bp
\noindent\includegraphics[width=\linewidth]{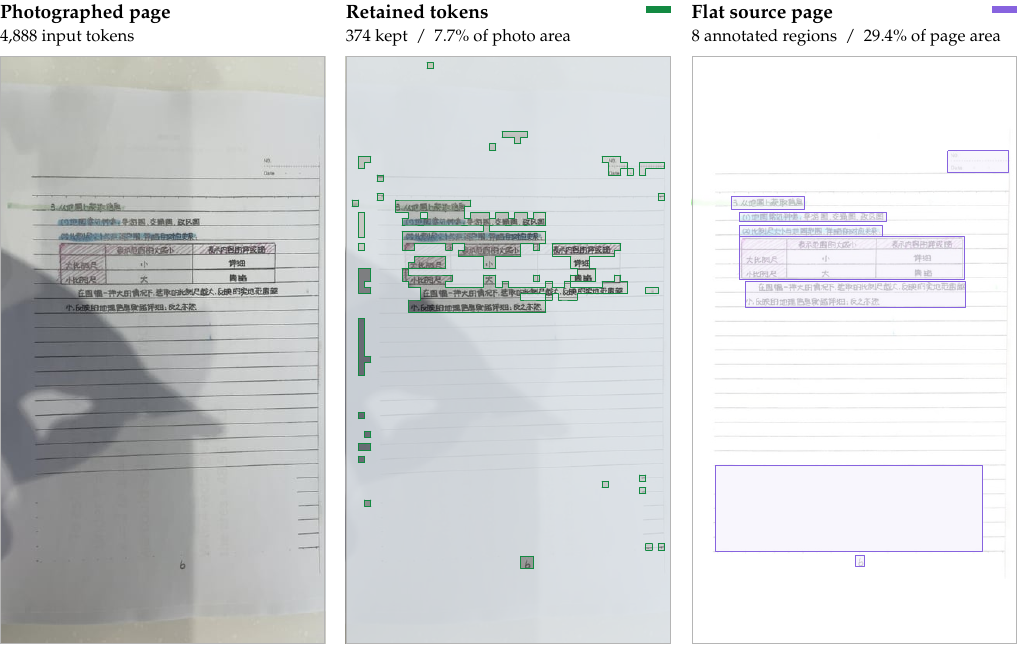}\par\vspace{1.5bp}
\captionof{figure}{A page of handwritten Chinese notes crossed by a shadow.}\label{fig:case_real5_light4}\par\vskip 5bp
\end{minipage}\hfill
\begin{minipage}[t]{\dimexpr0.487\linewidth\relax}\vspace{0pt}
\end{minipage}\hfill\par

\end{document}